\documentclass[pdflatex,sn-nature]{sn-jnl}

\usepackage{graphicx}%
\usepackage{multirow}%
\usepackage{amsmath,amssymb,amsfonts}%
\usepackage{amsthm}%
\usepackage{mathrsfs}%
\usepackage[title]{appendix}%
\usepackage{xcolor}%
\usepackage{textcomp}%
\usepackage{manyfoot}%
\usepackage{booktabs}%
\usepackage{algorithm}%
\usepackage{algorithmicx}%
\usepackage{algpseudocode}%
\usepackage{listings}%
\usepackage[nolist]{acronym}
\usepackage{xspace}
\usepackage{dirtytalk}
\usepackage[capitalise]{cleveref}
\usepackage{xurl}
\usepackage{bookmark}
\usepackage{tikz}
\usepackage{siunitx}
\usepackage{tabularx}
\usepackage{subcaption}
\usepackage{pgfplots}
\pgfplotsset{compat=1.18}
\usepgfplotslibrary{groupplots}

\acrodef{cnn}[CNN]{convolutional neural network}
\acrodef{cptac}[CPTAC]{Clinical Proteomic Tumor Analysis Consortium}
\acrodef{gan}[GAN]{generative adversarial network}
\acrodef{he}[HE]{hematoxylin and eosin}
\acrodef{luad}[LUAD]{lung adenocarcinoma}
\acrodef{lusc}[LUSC]{lung squamous cell carcinoma}
\acrodef{mil}[MIL]{multiple-instance learning}
\acrodef{ml}[ML]{machine learning}
\acrodef{nsclc}[NSCLC]{non-small-cell lung cancer}
\acrodef{roi}[ROI]{region of interest}
\acrodef{rvt}[RVT]{residual viable tumor}
\acrodef{tcga}[TCGA]{The Cancer Genome Atlas}
\acrodef{wsi}[WSI]{whole-slide image}
\acrodef{pcr}[pCR]{pathological complete response}
\acrodef{mpr}[MPR]{major pathological response}
\acrodef{dhmc}[DHMC]{Dartmouth-Hitchcock Medical Center}
\acrodef{cvc}[cvc]{clinical validation cohort}

\newcommand{\ie}{i.\,e.\xspace}

\providecommand*{\theHfigure}{\thesection.\arabic{figure}}
\providecommand*{\theHtable}{\thesection.\arabic{table}}

\usetikzlibrary{positioning}
\usetikzlibrary{matrix}

\definecolor{connective-tissue}{RGB}{73,0,106}
\definecolor{fat-tissue}{RGB}{145,1,122}
\definecolor{alveolar-tissue}{RGB}{216,47,148}
\definecolor{cartilage}{RGB}{230,191,121}
\definecolor{glands}{RGB}{225,223,0}
\definecolor{bronchus}{RGB}{248,123,168}
\definecolor{muscle}{RGB}{127,255,255}
\definecolor{macrophages}{RGB}{127,255,142}
\definecolor{vessels}{RGB}{192,0,0}
\definecolor{blood}{RGB}{255,127,127}
\definecolor{liquid}{RGB}{130,139,139}
\definecolor{tumor}{RGB}{47,152,230}
\definecolor{stroma}{RGB}{47,152,113}

\DeclareSIUnit[] \sample{\text{sample}}
\DeclareSIUnit[] \pixel{\text{pix}}

\theoremstyle{thmstyleone}%
\theoremstyle{thmstyletwo}%

\theoremstyle{thmstylethree}%

\begin{document}

\newgeometry{left=25mm,right=25mm,top=25mm,bottom=25mm}

\title[Image Analysis in Lung Histopathology Using Rule-based Synthetic Data]{Non-small cell lung cancer segmentation in computational pathology based on rule-based synthetic training data}

\author*[1,2]{\fnm{Leonid} \sur{Mill}}\email{lmill@mira.vision}
\author[1]{\fnm{Mathias} \sur{\"{O}ttl}}
\author[1]{\fnm{Jan} \sur{Truba\v{c}}}
\author[1]{\fnm{Daniel} \sur{Thiger}}
\author[1]{\fnm{Jonathan} \sur{Ganz}}
\author[1]{\fnm{Jana} \sur{Steenpa\ss{}}}
\author[1]{\fnm{Virgilio} \sur{Vogels}}
\author[1]{\fnm{Erik} \sur{Wollenweber}}
\author[1]{\fnm{Josephine K.} \sur{Buff}}
\author[3, 5, 6]{\fnm{Felix} \sur{Elsner}}\email{felix.elsner@uk-erlangen.de}
\author[4]{\fnm{Konrad} \sur{Steinestel}}\email{konradsteinestel@bundeswehr.org}
\author[2]{\fnm{Andreas} \sur{Maier}}\email{andreas.maier@fau.de}
\author[1]{\fnm{Frauke} \sur{Wilm}}\email{fwilm@mira.vision}

\affil[1]{\orgname{MIRA Vision Microscopy GmbH}, \city{Göppingen}, \country{Germany}}
\affil[2]{\orgname{Pattern Recognition Lab, Friedrich-Alexander-Universität (FAU) Erlangen-Nürnberg}, \city{Erlangen}, \country{Germany}}
\affil[3]{\orgdiv{Institute of Pathology}, \orgname{University Hospital Erlangen}, \city{Erlangen}, \country{Germany}}
\affil[4]{\orgdiv{Institute of Pathology and Molecular Pathology}, \orgname{Bundeswehrkrankenhaus Ulm}, \city{Ulm}, \country{Germany}}
\affil[5]{\orgdiv{Comprehensive Cancer Center EMN}, \orgname{University Hospital Erlangen, Friedrich-Alexander-Universität Erlangen-Nürnberg}, \city{Erlangen}, \country{Germany}}
\affil[6]{\orgdiv{Bavarian Cancer Research Center (BZKF)}, \city{Erlangen}, \country{Germany}}

\abstract{Deep learning in digital pathology is constrained by the acquisition, annotation and sharing of patient images. Here, we show that rule-based, parameterized synthetic data generation, which is fundamentally different from generative models, can represent normal lung architecture and complex tumor morphology without learned image generation. We implement it as the MIRA non-small cell lung cancer (NSCLC) simulation, in which expert-defined rules incorporate pathology knowledge to yield photo-realistic histopathology images with automatic pixel-level labels. A multiclass segmentation model trained exclusively on 15,000 synthetic NSCLC images transferred without fine-tuning to two real lung histopathology datasets (global Dice, 0.68 and 0.73; real-data baselines, 0.77 and 0.83). Its frozen encoder supported  lung cancer subtyping through multiple-instance learning (AUROC, 0.93). Applied without adaptation to 30 post-neoadjuvant NSCLC specimens, the model enabled automated residual viable tumor quantification that correlated with median assessments from 30 thoracic pathologists (Pearson $r$, 0.85). These findings support parameterized synthetic data generation as a scalable source of supervised training data for real lung cancer histopathology without learned generative image models or target-domain fine-tuning.}


\maketitle
\section{Introduction}\label{sec:introduction}
Lung cancer is the most frequently diagnosed cancer worldwide, with 2.5 million new cases and 1.8 million deaths in 2022 \cite{bray2024global}. Histologic evaluation remains the diagnostic gold standard, with accurate subtyping guiding prognosis and treatment selection~\cite{pan2024artificial,travis2020iaslc}. Whole-slide imaging has enabled \ac{ml}-based diagnostic support, initially focused on distinguishing \ac{luad}, \ac{lusc} and normal tissue~\cite{coudray2018classification}. However, lung specimens contain mixtures of tumor, stroma, inflammation, necrosis and therapy-related changes in cases of neoadjuvant therapy~\cite{dacic2023international,steinestel2026limited}. Segmentation models address this complexity by localizing and quantifying tissue components rather than assigning a single slide-level label~\cite{pan2024artificial,kludt2024next}.

\vspace{\baselineskip}
\noindent
One clinically important application is tumor regression assessment after neoadjuvant therapy in \ac{nsclc}~\cite{forde2022neoadjuvant}. While the proportion of \ac{rvt} is strongly associated with prognosis~\cite{deutsch2024association}, current recommendations rely on visual estimation within the tumor bed~\cite{junker1997tumour,travis2020iaslc}. Fibrosis, necrosis, inflammation and scattered tumor cells complicate this assessment~\cite{dacic2023international}. Indeed, an international study involving 30 thoracic pathologists found limited agreement despite standardized criteria~\cite{steinestel2026limited}. Segmentation could therefore support more objective and reproducible quantification.

\vspace{\baselineskip}
\noindent
Developing segmentation models, however, requires pixel-level annotations~\cite{spronck2026tissue}, making data acquisition and annotation major bottlenecks~\cite{wilm2023mind,tajbakhsh2020embracing,bertram2026data}. As \Cref{fig:figure-1} illustrates, conventional workflows depend on patient images and extensive expert annotation. Adding classes or rare patterns requires further examples, while differences in staining and scanning can reduce generalization~\cite{wilm2023mind,aubreville2024domain}. Privacy constraints further limit cohort assembly~\cite{lu2022federated}. Foundation models such as UNI, pretrained on more than \num{100000} whole-slide images~\cite{chen2024uni}, and Virchow2, pretrained on \num{3.1} million images~\cite{zimmermann2024virchow2}, improve label efficiency. Nevertheless, segmentation still requires spatial prediction architectures and annotations of the target tissue components~\cite{vitoria2025benchmark}.

\vspace{\baselineskip}
\noindent
Learned generative models~\cite{ibrahim2025generative}, including \acp{gan} and diffusion models, offer another route by augmenting training datasets~\cite{ottl2023improved,tschuchnig2020generative,pozzi2024generating}. However, they often provide limited control over tissue content~\cite{ottl2023improved,tschuchnig2020generative,pozzi2024generating,shrivastava2023nasdm,um2024minority}, and pixel-level labels are not inherently available~\cite{ottl2024style}. Mask conditioning improves control~\cite{shrivastava2023nasdm}, but preparing masks can require annotation, while dependence on training examples can leave uncommon patterns underrepresented~\cite{um2024minority,dombrowski2026data}.

\vspace{\baselineskip}
\noindent
By contrast, parameterized simulation~\cite{nikolenko2019synthetic} generates images from explicit tissue rules rather than learned image distributions~\cite{mill2025deep,franzen2024arctique}. This enables direct control over tissue morphology, spatial organization and appearance, while providing corresponding segmentation labels. Previous parameterized simulations in muscle and colon histopathology have demonstrated that rule-based synthetic images can support model transfer to real histopathology~\cite{mill2025deep}. Simulating malignant tissue, however, poses a substantially more complex modeling problem: it must capture normal tissue alongside heterogeneous tumor growth patterns and their spatial relationships with stroma, inflammation and necrosis. No published rule-based approach has demonstrated photorealistic simulation spanning this degree of normal and malignant tissue complexity. Such an interpretable framework could encode pathology expert knowledge in reusable rules, translate it into annotated training datasets and generate scarce morphological patterns on demand.

\vspace{\baselineskip}
\noindent
Here, we present a rule-based, parameterized simulator of normal lung and \ac{nsclc}, explicitly modeling tissue architecture, tumor growth patterns and the organization of tumor, stroma, inflammation and necrosis. A segmentation model trained exclusively on synthetic images with pixel-level labels for 17 tissue classes approached real-data-trained performance on real histopathology datasets. Its frozen features also supported subtyping through a multiple-instance learning classifier trained on slide-level labels. Applied without additional training or adaptation to an independent cohort from a multi-observer study \cite{elsner2025current} of \ac{nsclc} regression after neoadjuvant chemoimmunotherapy \cite{steinestel2026limited}, the model enabled \ac{rvt} quantification that correlated strongly with pathologist assessments. These findings demonstrate transfer from complex rule-based lung simulation to real patient specimens without learned image generation or real-image fine-tuning of the segmentation model.


\section{Results}\label{sec:experiments}
\begin{figure}[!htbp]
    \centering
    \includegraphics[width=0.85\textwidth]{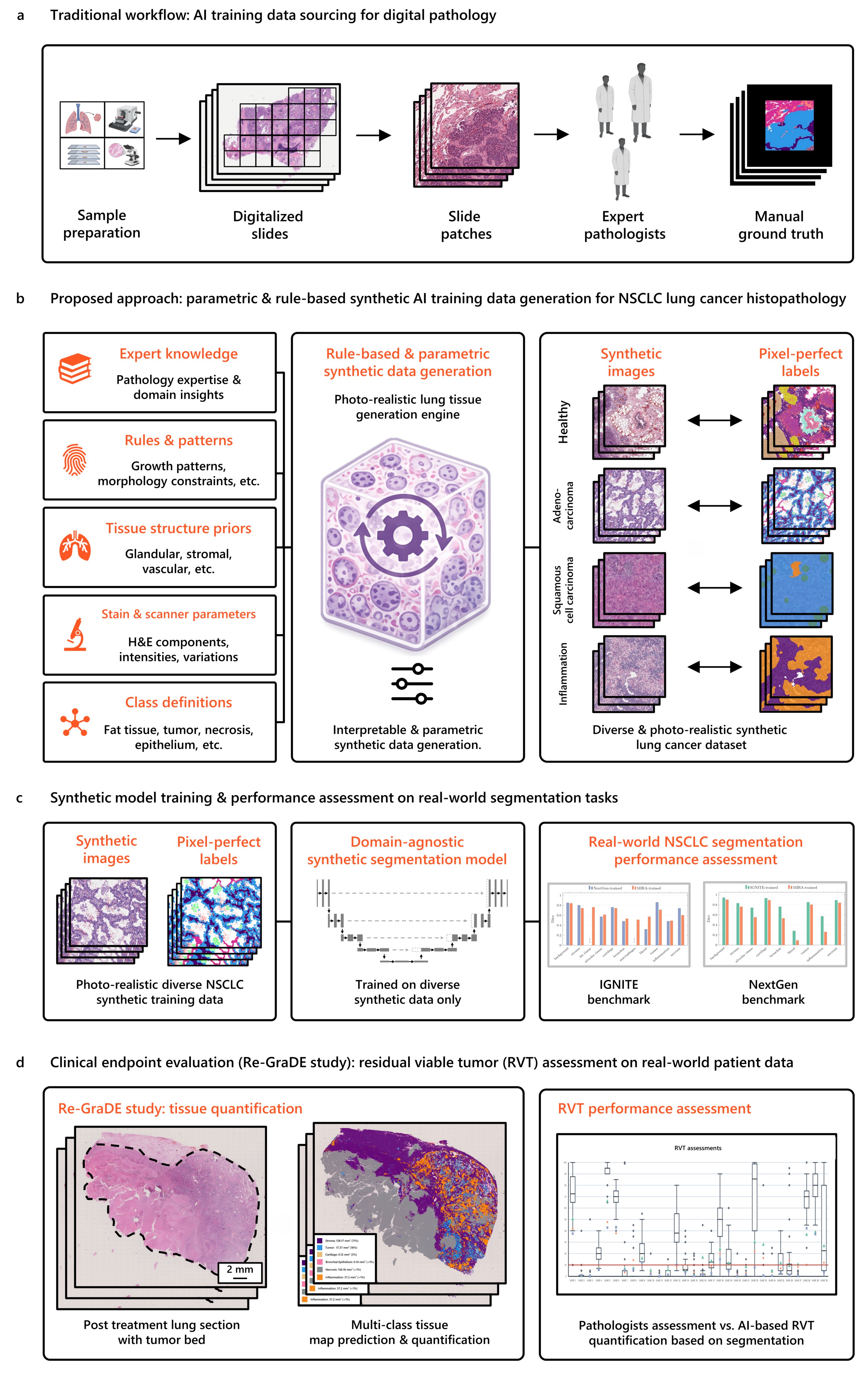}
    \caption{\textbf{Rule-based simulation for synthetic-only training in
lung histopathology.} 
\textbf{a} Conventional data preparation requires patient specimens and manual annotation. 
\textbf{b} Parametric \& rule-based \acf{nsclc} synthetic data generator based on expert-knowledge for the generation of lung histopathology images with pixel-level labels covering 17 tissue classes. 
\textbf{c} Lung cancer segmentation model trained exclusively on synthetic data is
evaluated on the real-world IGNITE and NextGen benchmarks. 
\textbf{d} Without additional training, the synthetic-trained model quantifies residual viable tumor (RVT) in the Re-GraDE cohort for comparison with pathologist assessments.}

    \label{fig:figure-1}
\end{figure}

We established a workflow that links rule-based simulation of lung histopathology to tissue segmentation and treatment-response assessment in real patient specimens (Fig.~\ref{fig:figure-1}). The workflow replaces image acquisition of real-world patient slides and manual annotation for segmentation-model training (Fig.~\ref{fig:figure-1}a) with the generation of synthetic images and corresponding
pixel-level labels. It comprises three stages: specification and simulation of tissue morphology, segmentation-model training using synthetic data alone, and evaluation on real histopathology datasets without additional fine-tuning.

\vspace{\baselineskip}
\noindent
First, we translated pathology expert knowledge into rules for lung architecture, cellular morphology and tumor growth patterns (Fig.~\ref{fig:figure-1}b). These covered alveolar, bronchial, stromal and vascular structures, with parameters controlling staining and image formation. The simulator represented normal lung, adenocarcinoma, squamous cell carcinoma and inflammation, generating images and spatially aligned labels for 17 tissue classes from the same tissue description, without manual annotation.

\vspace{\baselineskip}
\noindent
We then generated 15,000 synthetic \ac{nsclc} image patches to train a multiclass segmentation model, hereafter the \textit{MIRA} model, without real-image training data (Fig.~\ref{fig:figure-1}c). We evaluated segmentation without target-domain fine-tuning on IGNITE~\cite{spronck2026tissue} and NextGen~\cite{kludt2024next}, two real lung histopathology benchmarks with pixel-level reference annotations. Separately, we assessed the transferability of the model's frozen features for multiple-instance lung cancer subtyping on independent CPTAC lung adenocarcinoma and squamous cell carcinoma cohorts. Finally, we applied the model to the independent, multicenter Re-GraDE multi-observer cohort~\cite{steinestel2026limited}, comprising 20 post-neoadjuvant lung resection and 10 lymph node specimens (Fig.~\ref{fig:figure-1}d). We quantified \ac{rvt} within the tumor bed from predicted tissue maps and compared the estimates with assessments from 30 thoracic pathologists.




\subsection{Rule-based and parametric NSCLC generator}\label{subsec:simulation-results}
\begin{figure}[!htbp]
    \centering
    \includegraphics[width=0.85\textwidth]{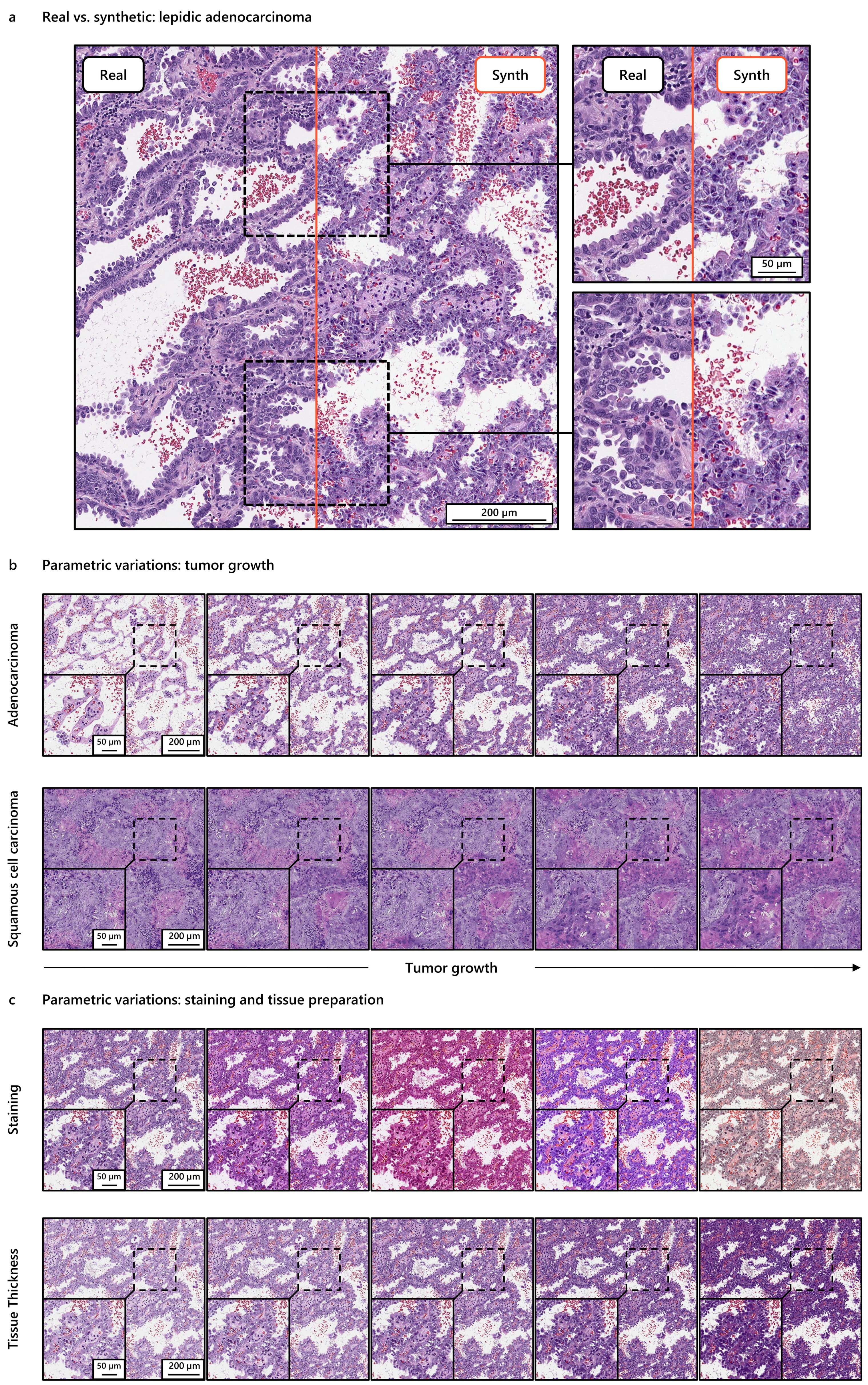}
    \caption{\textbf{Morphological detail and controlled variation in simulated lung histopathology.}
    \textbf{a} Real (left) and synthetic (right) lepidic adenocarcinoma with enlarged boxed regions.
    \textbf{b} Parameterized adenocarcinoma (top) and squamous cell carcinoma (bottom) growth patterns, with increasing simulated tumor density from left to right.
    \textbf{c} Variation in staining (top) and simulated section thickness (bottom) with tissue configuration held constant.
    Dashed boxes mark enlarged regions.
    Scale bars in b and c, 200\,\(\mu\)m (overview) and 50\,\(\mu\)m (detail).}
    \label{fig:figure-2}
\end{figure}

We developed a rule-based, parameterized \ac{nsclc} image generator that uses two-dimensional texturing rather than learned image generation or physical or chemical simulation. Expert-defined knowledge was encoded in human-readable rules specifying tissue organization and cellular morphology. The same tissue description generates both the synthetic images and their pixel-level labels. A comparison of real and synthetic lepidic adenocarcinoma illustrates the resulting detail at tissue and cellular scales (Fig.~\ref{fig:figure-2}a).

\vspace{\baselineskip}
\noindent
To capture architectural diversity, we defined rules for normal lung (see Supp. Figs.~\ref{supp:figure-3-normal}\,--\,\ref{supp:figure-4-parametric-variations-1}) and for \ac{luad} and \ac{lusc} morphology (Supp. Figs. \ref{supp:figure-1-LUAD}\,--\,\ref{supp:figure-6-parametric-examples}). Parameters control tumor cell content, organization and growth patterns (Supp. Figs. \ref{supp:figure-1-LUAD}\,--\,\ref{supp:figure-2-LUSC}), producing configurations from sparse to densely packed tumor (Fig.~\ref{fig:figure-2}b). Explicit parameter ranges also allow rare or atypical patterns, which are difficult to obtain and annotate in real cohorts, to be generated at chosen frequencies.

\vspace{\baselineskip}
\noindent
Independently of morphology, the generator varies staining, scanner-specific appearance and preparation-related effects (see Supp. Fig.~\ref{supp:figure-5-parametric-variations-2}), including section thickness, tissue folds and defocus. These alter color, contrast and texture while preserving tissue configuration and labels (Fig.~\ref{fig:figure-2}c). This separation enables exposure to laboratory- and scanner-related domain shifts~\cite{wilm2023mind} without images from the target domains.

\vspace{\baselineskip}
\noindent
Throughout development, input from multiple pathologists and technical review guided refinement of morphological constraints, parameter ranges and label generation (\cref{subsec:synthetic-data-generation}). The resulting generator produces normal and malignant lung images with dense, spatially exact pixel-level labels.




\subsection{Synthetic NSCLC dataset}
\label{subsec:dataset-results}
\begin{figure}[!htbp]
    \centering
    \includegraphics[width=0.85\textwidth]{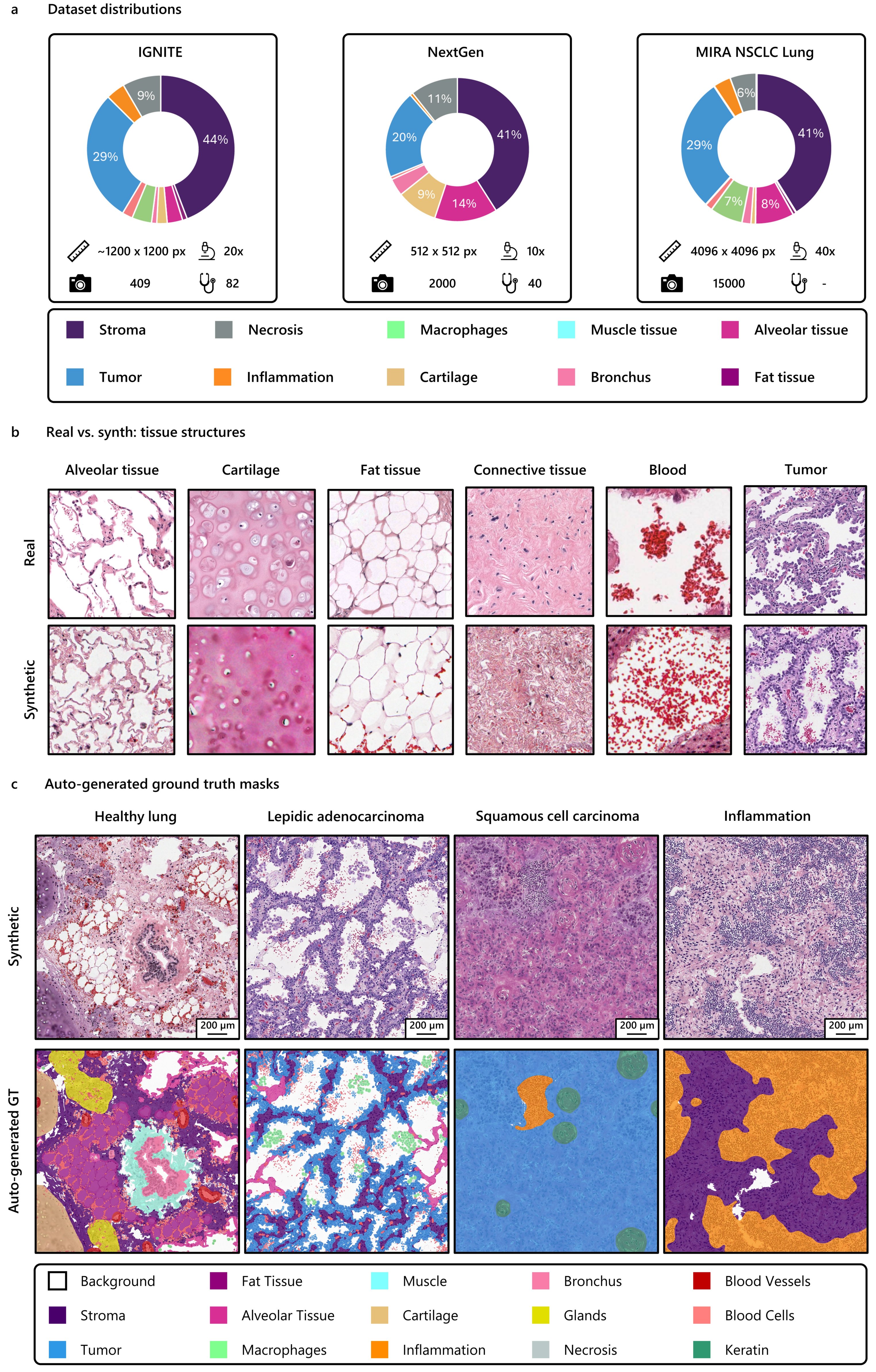}
    \caption{\textbf{Datasets and synthetic examples.}
\textbf{a} Pixel-level class distributions, image size, magnification,
number of images and number of patients for the real IGNITE and NextGen
benchmarks and the synthetic MIRA dataset.
\textbf{b} Exemplary comparison of real (top) vs. synthetic (bottom) images of selected
tissue subtypes.
\textbf{c} Synthetic images (top) with automatically generated
ground-truth masks (bottom) for normal lung, lepidic adenocarcinoma,
squamous cell carcinoma and inflammation. Scale bars, 200\,\(\mu\)m.}
    \label{fig:figure-3}
\end{figure}

We used the MIRA lung simulation to generate \num{15000} synthetic
images (4096\,$\times$\,4096 pixels, 40$\times$ magnification) with dense
pixel-level annotations for 17 tissue classes (Fig.~\ref{fig:figure-3}). The dataset covers normal lung tissue, lung adenocarcinoma, squamous cell carcinoma, inflammation and necrosis. It includes alveolar and bronchial structures, connective and adipose tissue, cartilage, blood vessels, blood cells and macrophages, together with tumor tissue and associated stromal, inflammatory and necrotic changes. Modeled tumor morphologies include lepidic, acinar, papillary, micropapillary and solid adenocarcinoma growth patterns, and keratinizing and non-keratinizing squamous cell carcinoma. Expert-defined rules and parameter ranges control tissue composition, spatial organization and cellular features, including cell density and nuclear size. Rare \ac{nsclc} subtypes, such as pleomorphic carcinoma, have not been simulated.

\vspace{\baselineskip}
\noindent
Class composition of the synthetic dataset resembled that of the two
real-world benchmarks used for evaluation, IGNITE and NextGen
(Fig.~\ref{fig:figure-3}a). Stroma and tumor were the
dominant classes in all three datasets (MIRA: 41\% and 29\,\% of pixels;
IGNITE: 44\,\% and 29\,\%; NextGen: 41\,\% and 20\,\%). The remaining classes,
including necrosis, inflammation, alveolar tissue and macrophages,
each made up a smaller share. The benchmarks differ from each other and
from the synthetic data in resolution, magnification and cohort size
(IGNITE: 409 images from 82 patients at 20$\times$; NextGen: 2000 images
from 40 patients at 10$\times$). 

\vspace{\baselineskip}
\noindent
At the level of individual tissue structures, synthetic images
reproduced the characteristic appearance of their real counterparts. Fig.~\ref{fig:figure-3}b shows direct comparison of real vs. synthetic image patches for alveolar tissue, cartilage, adipose tissue, connective tissue, red blood cells and tumor.

\vspace{\baselineskip}
\noindent
Annotations were auto-generated together with each image and required no
manual labeling. The resulting ground truth segmentation masks include tissue compartments for a variety of classes including tumor, stroma,
inflammation, necrosis, keratin and glands, in normal lung and in both
tumor types (Fig.~\ref{fig:figure-3}c). Because label and
image derive from the same tissue description, labels are exact by
construction.




\subsection{Dataset coverage}
\label{subsec:segmentation-results-quantitative}
\begin{figure}[!htbp]
    \centering
    \includegraphics[width=0.80\textwidth]{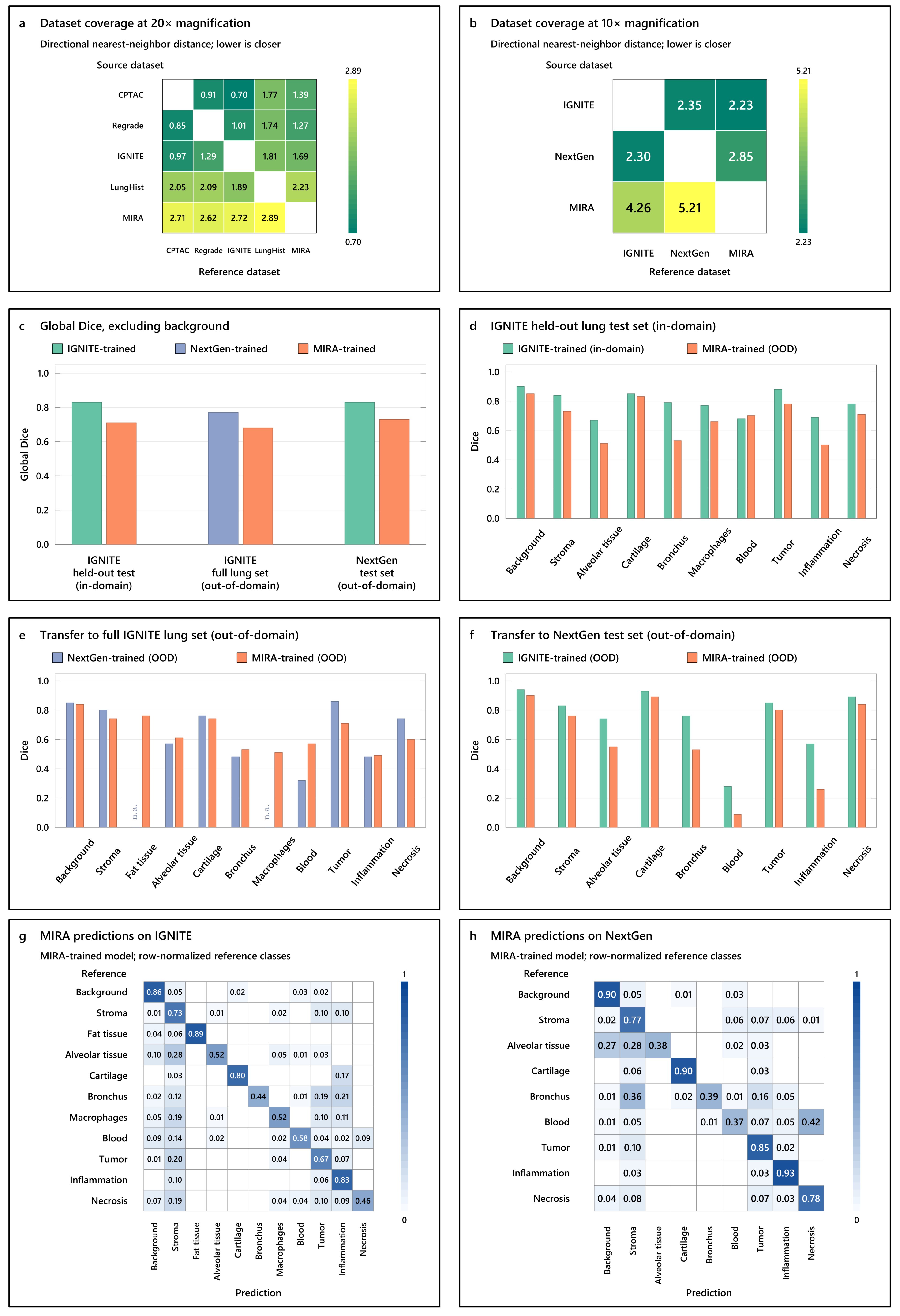}
    \caption{\textbf{Synthetic-only training transfers to real lung histopathology.}
    \textbf{a,b} Directional nearest-neighbor feature distances at 20\(\times\) (a) and 10\(\times\) (b); lower values indicate closer coverage.
    \textbf{c} Global Dice excluding background for synthetic-trained MIRA and real-data baselines.
    \textbf{d\,--\,f} Class-specific Dice on held-out IGNITE images (d), the full IGNITE lung set (e) and the NextGen evaluation set (f).
    \textbf{g,h} Row-normalized confusion matrices on IGNITE (g) and NextGen (h), with reference classes in rows and predictions in columns.
    All models share the same architecture and training framework; MIRA uses synthetic training data only, without real-image fine-tuning.
    OOD, out-of-domain; n.a., unavailable. Blank cells indicate zero values.}
    \label{fig:figure-4}
\end{figure}

To assess how well synthetic images covered real lung histopathology in feature space, we compared the MIRA dataset with four independent real image sources: the IGNITE segmentation benchmarks, CPTAC lung cancer images, and the post-treatment Re-GraDE cohort. We embedded real and synthetic images using the OpenMidnight foundation model~\cite{grandhi2026openmidnight}. For each source image, we measured the cosine distance to its nearest target image and averaged these distances. Lower values indicate closer coverage of the source by the target dataset. Because coverage is directional, we evaluated both directions and compared them with distances between real datasets (\cref{fig:figure-4}a,b). All distances are scaled by \(10^4\).

\vspace{\baselineskip}
\noindent
At \(20\times\), distances from real datasets to MIRA were broadly comparable to those between real datasets (\cref{fig:figure-4}a): 1.39 for CPTAC, 1.27 for ReGrade, and 1.69 for IGNITE, compared with 0.70\,--\,2.09 between real datasets. Coverage was therefore broadly similar. Reverse distances, from MIRA to real datasets, were consistently higher (2.62\,--\,2.89), suggesting additional synthetic feature-space variation. However, these distances cannot distinguish plausible tissue variation from synthetic artifacts.

\vspace{\baselineskip}
\noindent
Because NextGen was available only at \(10\times\), we downsampled IGNITE for comparison (\cref{fig:figure-4}b). The same directional pattern persisted: distances from IGNITE and NextGen to MIRA were 2.23 and 2.85, compared with 2.35 and 2.30 between the real datasets. Reverse distances were higher, at 4.26 from MIRA to IGNITE and 5.21 from MIRA to NextGen.

\subsection{Quantitative semantic segmentation results}
\vspace{\baselineskip}
\noindent
We next trained MIRA, a segmentation model trained exclusively on synthetic images to distinguish 17 classes, including background, normal tissue components, adenocarcinoma, keratinizing and non-keratinizing squamous cell carcinoma, inflammation, necrosis and liquid. We evaluated performance on IGNITE and NextGen without fine-tuning, making both evaluations out-of-domain (OOD) for MIRA. Real-data baselines used the same architecture and training framework (\cref{subsec:network}), and tissue labels were harmonized for comparison (see Supp. Fig.~\ref{supp:figure-7-class-harominzation}). Dataset and evaluation details are provided in \cref{sec:segmentation_datasets}.

\vspace{\baselineskip}
\noindent
On 97 held-out IGNITE lung images, MIRA achieved a global Dice~\cite{dice1945measures} excluding background of 0.71, compared with 0.83 for the model trained on the official IGNITE training partition (in-domain model); tumor Dice was 0.78 versus 0.88 (\cref{fig:figure-4}c,d). Differences were larger for alveolar tissue, bronchus and inflammation, but smaller for cartilage and necrosis. Blood segmentation was comparable, with MIRA scoring slightly higher.

\vspace{\baselineskip}
\noindent
For cross-dataset comparison, we evaluated MIRA and the NextGen-trained model on all 327 IGNITE lung images (\cref{fig:figure-4}e). Global Dice was 0.68 versus 0.77, and tumor Dice was 0.71 versus 0.86. Although MIRA scored lower overall, it performed better for alveolar tissue, bronchus, blood and inflammation. Thus, its relative performance depended on the baseline's training domain. On 2,000 NextGen images, MIRA achieved a global Dice of 0.73 versus 0.83 for the IGNITE-trained model, with a smaller tumor Dice difference of 0.80 versus 0.85 (\cref{fig:figure-4}f). Differences were also smaller for cartilage and necrosis, but larger for alveolar tissue, bronchus and inflammation. MIRA therefore transferred to both real datasets, although aggregate performance remained below the real-data baselines.

\vspace{\baselineskip}
\noindent
Confusion matrices revealed remaining errors between alveolar tissue and stroma, and between bronchus and tumor or inflammation (\cref{fig:figure-4}g,h). However, some disagreements may reflect annotation conventions, particularly for alveolar tissue, stroma, blood and inflammation. Quantitative metrics should therefore be considered alongside spatial predictions. Supp. Figs.~\ref{supp:figure-8-qualitative-IGNITE-1}\,--\,\ref{supp:figure-12-qualitative-IGNITE-5} illustrate how different annotation rules can change the assessment of the same MIRA predictions.




\subsection{Qualitative semantic segmentation performance}
\label{subsec:segmentation-results-qualitative}
\begin{figure}[!htbp]
    \centering
    \includegraphics[width=0.85\textwidth]{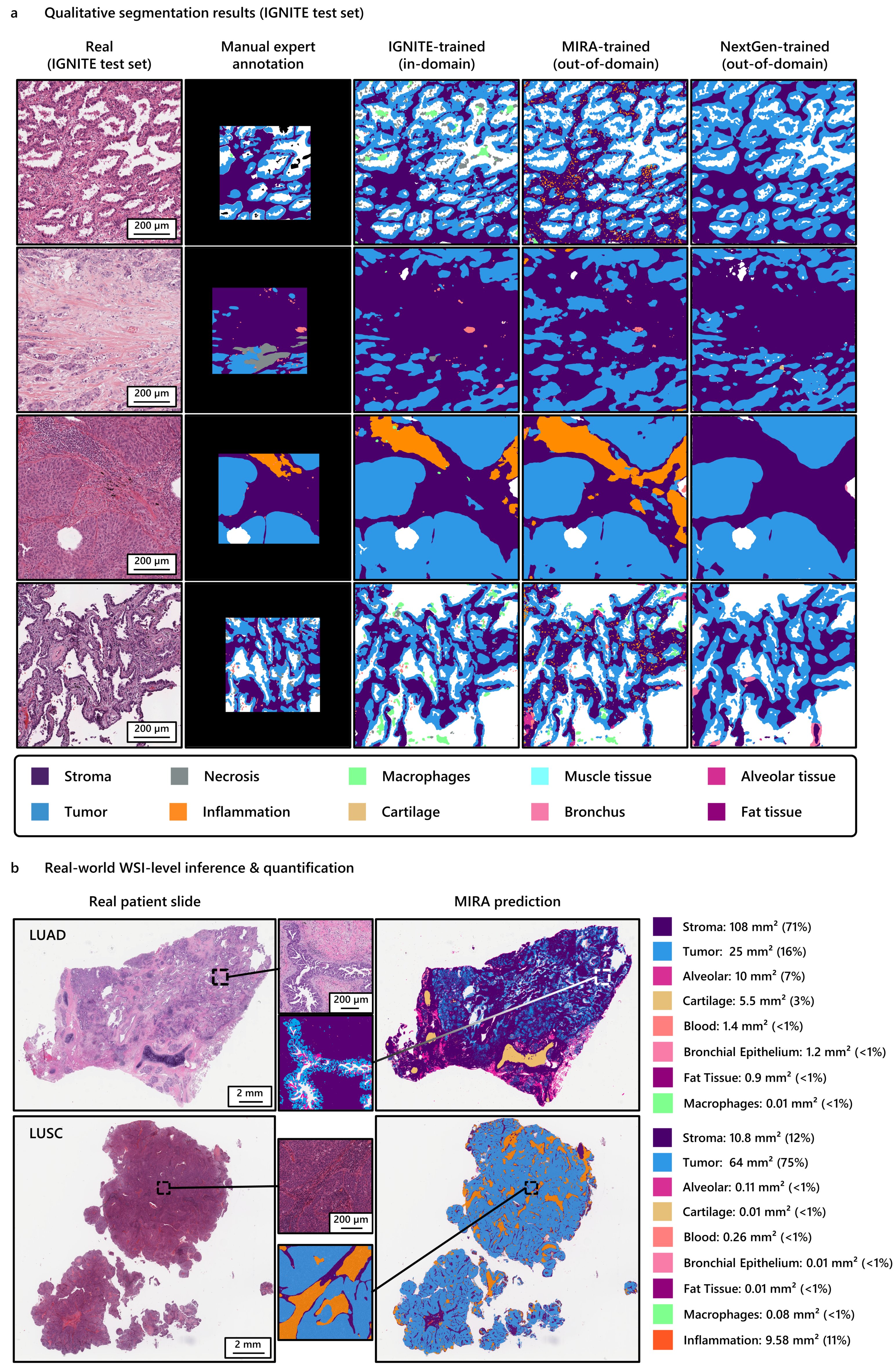}
    \caption{\textbf{Qualitative segmentation and whole-slide tissue
quantification on real lung histopathology.}
\textbf{a} IGNITE test images, manual reference annotations and predictions
from IGNITE-trained, MIRA-trained and NextGen-trained models.
Black regions in the reference panels indicate areas without
displayed annotations.
\textbf{b} Whole-slide images of lung adenocarcinoma (LUAD) and lung squamous
cell carcinoma (LUSC), corresponding MIRA predictions and predicted
tissue-class areas and proportions. Crops show the indicated
regions. Scale bars, 200\,\(\mu\)m (a and crops in b) and 2\,mm
(whole-slide images).}
    \label{fig:figure-5}
\end{figure}

Qualitative comparisons illustrated both shared tissue delineation and differences in prediction granularity between synthetic- and real-data-trained models (Fig.~\ref{fig:figure-5}a). Across the selected IGNITE examples, MIRA delineated tumor structures and intervening stroma, while also predicting small inflammatory regions within these compartments. In the first adenocarcinoma example, these predictions were more spatially detailed than the reference annotation and real-data-trained model outputs. Such differences highlight the importance of distinguishing prediction errors from differences in annotation granularity when interpreting quantitative agreement. The MIRA model additionally predicted small inflammatory regions within areas largely labeled as stroma in the reference annotation. These discrepancies could reflect either finer segmentation granularity or false-positive inflammatory predictions and require expert adjudication. For more qualitative results, see Supp. Figs.~\ref{supp:figure-8-qualitative-IGNITE-1}\,--\,\ref{supp:figure-15-qualitative-NextGen-3}.

\vspace{\baselineskip}
\noindent
Whole-slide application produced tissue maps and class-specific area measurements in both \ac{luad} and \ac{lusc}, extending synthetic-trained segmentation from image patches to complete sections (Fig.~\ref{fig:figure-5}b), enabling measurement of tissue-class areas and proportions across each section. Enlarged regions illustrate tumor-stroma delineation and localized inflammatory predictions (see also Supp. Fig.~\ref{supp:figure-16-qualitative-CPTAC}).




\subsection{NSCLC subtyping}\label{subsec:subtyping-results}
Distinguishing \ac{luad} from \ac{lusc} is a standard task in computational lung histopathology and is commonly used to benchmark histopathology foundation models \cite{neidlinger2025benchmarking}.

\vspace{\baselineskip}
\noindent
To assess whether representations learned from synthetic histopathology
transfer beyond tissue segmentation, we evaluated the MIRA encoder
for \ac{luad} versus \ac{lusc} classification using \ac{mil}. We extracted patch features from real \ac{cptac}
slides using frozen MIRA, IGNITE- and NextGen-trained segmentation
encoders and an ImageNet-pretrained~\cite{deng2009imagenet} encoder, then trained downstream
\ac{mil} classifiers using the framework presented in~\cite{campanella2025clinical, neidlinger2025benchmarking} (Fig.~\ref{fig:figure-6}a). Encoder weights remained fixed throughout, allowing comparison of the representations without adaptation to
the subtyping task.

\vspace{\baselineskip}
\noindent
The MIRA encoder achieved an AUROC of \(0.93 \pm 0.03\), compared
with \(0.95 \pm 0.01\) for IGNITE, \(0.93 \pm 0.07\) for NextGen
and \(0.89 \pm 0.10\) for ImageNet
(Fig.~\ref{fig:figure-6}b). Balanced accuracy was
\(0.83 \pm 0.03\) for MIRA, \(0.86 \pm 0.04\) for IGNITE,
\(0.78 \pm 0.17\) for NextGen and \(0.76 \pm 0.09\) for
ImageNet. These results indicate that an encoder trained on
synthetic images for tissue segmentation can provide features
that support tumor subtyping in real patient specimens.




\subsection{RVT quantification after neoadjuvant therapy}
\begin{figure}[!htbp]
    \centering
    \includegraphics[width=0.85\textwidth]{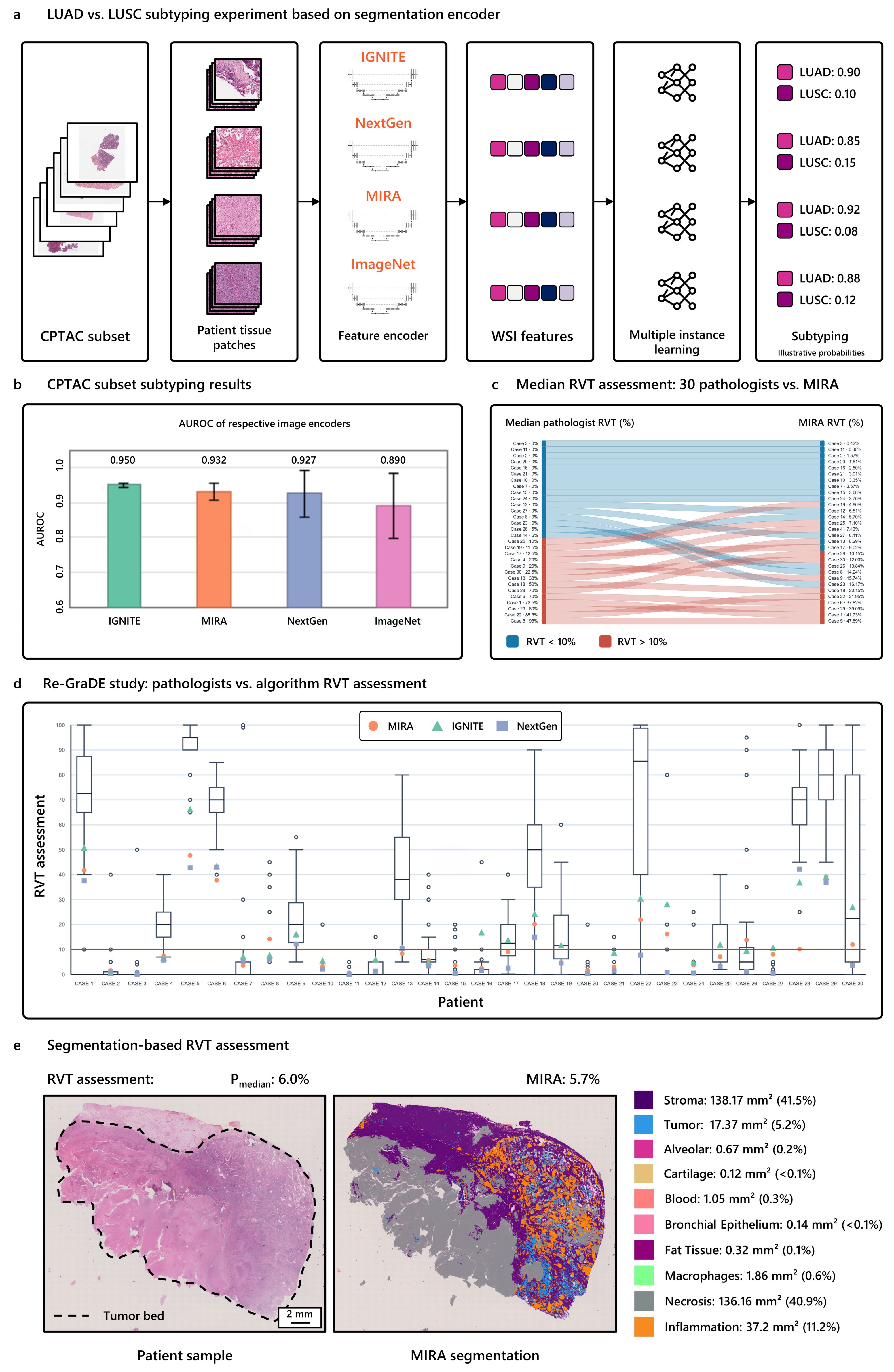}
    \caption{\textbf{NSCLC subtyping and RVT assessment.}
    \textbf{a,b} Frozen-encoder features support multiple-instance learning classification of LUAD versus LUSC on CPTAC slides (a), with performance by encoder (b).
    \textbf{c} Median pathologist versus MIRA \acf{rvt} estimates, colored by the 10\,\% threshold.
    \textbf{d} Pathologist rating distributions and tumor-bed \ac{rvt} estimates from MIRA (circles), IGNITE (triangles) and NextGen (squares) models for each specimen. Box plots show the distribution of pathologist assessments; the red horizontal line indicates the 10\,\% \ac{rvt} threshold.
    \textbf{e} Post-treatment specimen, tumor-bed outline and MIRA segmentation with tissue quantification. Scale bar, 2\,mm. MIRA was not fine-tuned for \ac{rvt} assessment.}
    \label{fig:figure-6}
\end{figure}

To evaluate the MIRA segmentation model for treatment-response assessment, we applied it without additional fine-tuning to 20 lung resection and 10 lymph node specimens from the multicenter inter-observer study by Steinestel et al.~\cite{steinestel2026limited}. For each specimen, we calculated \ac{rvt} as the percentage of segmented tumor area within a manually delineated tumor bed~\cite{travis2020iaslc}. Restricting the analysis to the tumor bed aligns the algorithmic measurement with pathologist assessment by excluding uninvolved tissue. For comparison, we derived \ac{rvt} estimates from the IGNITE and NextGen models using the same procedure. We compared all algorithmic estimates with the median ratings of 30 thoracic pathologists. \Cref{fig:figure-6} shows these comparisons alongside an exemplary \ac{wsi} segmentation and its resulting tissue quantification (see Supp. Fig.~\ref{supp:figure-17-regrade-lung} for qualitative whole-slide segmentation of lung tissue and Supp. Fig.~\ref{supp:figure-18-regrade-lymphnode} for lymph node tissue).

\vspace{\baselineskip}
\noindent
The box plots show substantial case-specific variation in \ac{rvt} estimates among pathologists, reflected by wide interquartile ranges and, in several cases, long whiskers. Algorithmic estimates from the three models often lay within, or close to, the corresponding observer range, but generally fell below the pathologist median. This shift was most pronounced for the NextGen model (blue), whereas MIRA (orange) and IGNITE (green) showed broadly similar case-level behavior. No model was uniformly closest to the observer median across specimens, and the visual comparison does not indicate a consistent performance advantage of one model over the others.

\vspace{\baselineskip}
\noindent
Across all 30 cases, MIRA-derived \ac{rvt} showed a strong positive association with median pathologist assessments (Pearson \(r=0.85\); 95\,\% CI, 0.67\,--\,0.96). On the same specimens, correlations were similarly high for the IGNITE model (\(r=0.88\); 95\,\% CI, 0.74\,--\,0.95) and the NextGen model (\(r=0.88\); 95\,\% CI, 0.70\,--\,0.98). The correlation of MIRA was higher for lung resections (\(r=0.94\); 95\,\% CI, 0.76\,--\,0.99) than for lymph node specimens (\(r=0.70\); 95\,\% CI, 0.04\,--\,0.96). However, the small number of lymph node samples and their wide confidence interval hinder firm comparisons between specimen types.

\vspace{\baselineskip}
\noindent
At the clinical threshold of \(\leq10\,\%\) versus \(>10\,\%\) \ac{rvt}, the MIRA-derived classification agreed with the median pathologist classification in 77\,\% of cases (95\,\% CI, 60\,\%\,--\,90\,\%), with Cohen's \(\kappa=0.52\) (95\,\% CI, 0.19\,--\,0.80)~\cite{cohen1960coefficient}. Using \(\leq10\,\%\) \ac{rvt} as the positive class, sensitivity was 82\,\% (95\,\% CI, 62\,\%\,--\,100\,\%) and specificity was 69\,\% (95\,\% CI, 43\,\%\,--\,92\,\%).

\vspace{\baselineskip}
\noindent
Despite this correlation and threshold agreement, MIRA estimates were systematically lower than observer medians. MIRA-derived estimates showed a mean signed difference of \(-9.93\) percentage points (95\,\% CI, \(-17.79\) to \(-2.88\)) and a mean absolute error to 15.06 percentage points (95\,\% CI, 9.31\,--\,21.49). Although the algorithmic estimate fell within the full observer range in 25 of 30 cases, it lay within the observer inter-quartile range in only six cases (Fig.~\ref{fig:figure-6}d).

\vspace{\baselineskip}
\noindent
To contextualize the algorithm-observer differences, we quantified inter-observer agreement among the pathologists. Krippendorff's alpha~\cite{hayes2007answering} was 0.63 at the 10\,\% threshold (95\,\% CI, 0.48\,--\,0.75) and 0.77 for continuous \ac{rvt} assessment across 893 ratings (95\,\% CI, 0.60\,--\,0.86). Continuous-scale reliability was 0.81 for lung resections (95\,\% CI, 0.54\,--\,0.90) and 0.69 for lymph nodes (95\,\% CI, 0.32\,--\,0.87). The mean within-case standard deviation of pathologist ratings was 12.76 percentage points (95\,\% CI, 9.81\,--\,15.86; range, 1.43\,--\,38.97). When each pathologist was compared with the median assessment of the remaining observers, the mean absolute error was 8.54 percentage points (95\,\% CI, 5.85\,--\,11.54). The MIRA-derived mean absolute error exceeded this leave-one-out observer benchmark by 6.52 percentage points (95\,\% CI, 1.09\,--\,12.26).




\section{Discussion}\label{sec:discussion}
In this study, we show that parametric, rule-based simulation can capture the architectural and morphological complexity of lung cancer sufficiently to train a segmentation model that transfers to real patient specimens. Without learned image generation or real-image fine-tuning, MIRA approached the multiclass segmentation performance of real-data-trained models, provided transferable features for lung cancer subtyping and enabled residual viable tumor quantification after neoadjuvant therapy. To our knowledge, this is the first demonstration that explicitly specified tissue rules can support this combination of complex malignant tissue simulation, model training and downstream analysis of real-world cancer specimens. Earlier approaches, such as SYNTA \cite{mill2025deep} and Arctique \cite{franzen2024arctique}, addressed comparatively constrained tissue patterns in muscle and colon histopathology. Building on our previous demonstration in muscle histopathology (SYNTA), this work makes a substantial methodological and technological advance by extending explicit tissue simulation to heterogeneous malignant lung architecture and demonstrating synthetic-to-real transfer across multiclass segmentation and additional downstream analyses.

\vspace{\baselineskip}
\noindent
The central advantage of this approach is a route to transfer expert knowledge of tissue and pathology-specific patterns into AI systems for real-world tissue analysis and quantification. Rather than repeatedly annotating individual patient images, experts encode this knowledge in reusable rules for tissue architecture, cellular morphology and appearance. Here, these rules represent multiple adenocarcinoma growth patterns, squamous cell carcinoma and their relationships with stromal, inflammatory and necrotic components. Because images and spatially aligned labels arise from the same tissue description, pathological knowledge becomes reusable at the level of training-data generation. Successful transfer to real specimens demonstrates that these explicit representations capture tissue distinctions useful for learning without a learned image generator. Extending the simulation could therefore introduce new patterns or classes, subject to expert validation, while the resulting non-patient-derived images could facilitate sharing of annotated training data.

\vspace{\baselineskip}
\noindent
The segmentation results provide direct evidence of this transfer. Synthetic-only training achieved global Dice scores of 0.68\,--\,0.73, compared with 0.77\,--\,0.83 for real-data baselines using the same architecture and training framework. Although aggregated performance remained lower, MIRA approached real-data-trained performance for several tissue classes and exceeded the cross-dataset baseline for selected classes on IGNITE, without target-dataset adaptation. Remaining discrepancies, particularly those involving bronchial structures, identify priorities for expanding morphological coverage. Parameterized generation provides a basis for investigating these errors in relation to specific tissue generators, parameter ranges and spatial relationships, thereby guiding targeted refinement of the training data.

\vspace{\baselineskip}
\noindent
Interpreting these comparisons also requires consideration of the manual reference annotations. Harmonizing class names does not eliminate differences in tissue definitions or boundary conventions, particularly for alveolar tissue, stroma, blood and inflammation (Supp. Fig.~\ref{supp:figure-7-class-harominzation}). For example, both MIRA and real-data-trained models assigned regions labeled as alveolar tissue to stroma, indicating that disagreement cannot be attributed solely to synthetic training. Moreover, finer predictions may be penalized when reference annotations use broader regional definitions, although greater detail does not necessarily imply greater accuracy. Complementing these spatial observations, directional nearest-neighbor distances revealed differences between synthetic and real feature spaces that did not prevent downstream transfer. Beyond segmentation, the learned representations supported \ac{mil}-based discrimination of \ac{luad} and \ac{lusc}. With encoder weights frozen, MIRA achieved an AUROC of 0.93, compared with 0.95 for IGNITE, 0.93 for NextGen and 0.89 for ImageNet. Although the downstream classifier was trained on labeled real slides, the encoder required no adaptation, indicating that synthetic segmentation training can yield features informative for slide-level tumor classification.

\vspace{\baselineskip}
\noindent
The \ac{rvt} analysis provides a clinically focused test of transfer to post-treatment lung cancer specimens. Applied without additional training or adaptation, MIRA enabled \ac{rvt} quantification after neoadjuvant chemoimmunotherapy despite treatment-related changes, including altered tumor-cell nuclei, not being explicitly represented in the simulation. Tumor-bed estimates correlated with median pathologist assessments (\(r=0.85\)) and agreed with the median pathologist classification at the 10\,\% threshold in 77\,\% of cases. Correlations with pathologist assessments were in a similar range for the real-data-trained IGNITE and NextGen models (\(r=0.88\) for both), and MIRA estimates correlated strongly with IGNITE estimates (\(r=0.91\); see Supp. Fig.~\ref{supp:figure-19-regrade-pearson}). Together, these results indicate that tissue distinctions learned exclusively from simulated images remained informative in lung cancer specimens after neoadjuvant therapy. Nevertheless, MIRA's tumor-bed estimates were systematically lower than observer medians, and their absolute error exceeded the leave-one-out pathologist benchmark. IGNITE and NextGen also produced lower estimates in several high-\ac{rvt} specimens, showing that this pattern was also present in models trained on real histopathology images. The absence of simulated lymph node tissue may have contributed to MIRA's lower correlation in lymph node specimens~\cite{curto2026artificial}, although the small sample and wide confidence interval hinder firm conclusions.

\vspace{\baselineskip}
\noindent
Systematically lower AI-derived \ac{rvt} estimates have also been reported in comparable studies~\cite{dacic2024artificial,lee2026diagnostic,dacic2026machine,curto2026artificial}. Because median pathologist assessments do not necessarily constitute a true gold standard, the present study cannot determine whether the difference reflects segmentation errors, differences in tissue-compartment definitions, visual-estimation bias or a combination of these factors. Inter-observer variation may itself partly arise from differences in identifying and delineating tumor-bed boundaries, particularly in post-treatment specimens with fibrosis, necrosis, inflammation or scattered viable tumor cells. The observed discrepancy therefore limits direct interchangeability with conventional assessment. Further work should distinguish these potential sources of disagreement, with particular attention to tumor-bed definition, viable-tumor classification and treatment-related morphology.

\vspace{\baselineskip}
\noindent
More broadly, parameterized simulation makes such refinement experimentally accessible. Errors associated with particular structures can motivate changes to rules, parameter ranges or spatial constraints, followed by regeneration and reevaluation of the training data. The same principle could support targeted coverage of rare morphologies that are difficult to assemble in annotated cohorts, although improvements in rare-pattern performance or cross-domain robustness remain to be demonstrated. This flexibility does not remove the need for biological validation: generating more images cannot recover omitted biology, and individually plausible components may still form implausible combinations. Expert review and independent evaluation therefore remain essential.

\vspace{\baselineskip}
\noindent
Several limitations define the next stage of development. Evaluation was confined to lung histopathology, with uneven performance across tissue classes, and controlled ablations are needed to establish the contributions of individual morphological and appearance parameters. Comparisons with mixed synthetic-real training would further clarify where synthetic-only training is most useful. In addition, the \ac{rvt} analysis included only 30 specimens and relied on manually delineated tumor beds, motivating larger validation studies and further development of automated region identification. These limitations qualify the scope of the findings but do not alter the central observation that synthetic segmentation training data alone enabled substantial real-world transfer.

\vspace{\baselineskip}
\noindent
Together with our earlier work in muscle histopathology \cite{mill2025deep}, these findings establish rule-based tissue simulation as a viable training-data strategy and extend its scope to complex malignant lung tissue. By combining explicit expert-defined rules incorporating pathology knowledge with automatically generated annotations, the MIRA \ac{nsclc} lung generator enables synthetic-only training that approaches real-data-trained segmentation performance and yields representations useful for subtyping and post-treatment quantification. In doing so, it makes expert knowledge reusable at the level of training-data generation, opening a route to deliberately constructed pathology datasets rather than relying exclusively on annotated patient images. Whether this approach can replace patient-derived training data more broadly remains unproven; extension to additional organs and biomarker expression data will test its applicability beyond morphological analysis of lung cancer.

\newpage


\section{Methods}\label{sec:methods}
The following sections provide details on the development of the MIRA lung simulation, composition details for the MIRA lung dataset and reference datasets, and implementation details for the MIRA lung segmentation model.




\subsection{Synthetic data generation}\label{subsec:synthetic-data-generation}
The MIRA lung simulation was developed in an iterative refinement process using domain-expert input and feedback from technical and medical reviewers, including adjustments to morphological constraints and parameter ranges.

\subsubsection{Knowledge specification and reference curation}
A structured knowledge base was assembled with domain experts to specify the tissue components, biological and visual properties, spatial relationships and morphological variation required for the MIRA lung simulation. The experts also selected the target classes and defined the criteria for distinguishing them. These definitions determined the semantic labels generated by the MIRA lung simulation and, consequently, the classes learned by the MIRA segmentation model. In principle, the approach can accommodate any class that is visually identifiable in histopathology images and for which coherent decision boundaries can be defined relative to all other target classes.

\vspace{\baselineskip}
\noindent
Reference boards organized the knowledge specification by normal tissue and pathological pattern. The MIRA lung simulation included alveolar structures and macrophages, connective tissue, vessels and bronchial components, including respiratory epithelium, glands, smooth muscle and cartilage. The pathological specification covered lepidic, acinar, papillary, micropapillary and solid adenocarcinoma growth patterns, as well as keratinizing and non-keratinizing squamous cell carcinoma. Associated changes included necrosis, desmoplasia, and lymphoplasmacytic infiltration. Together, these specifications defined the morphological scope represented by the MIRA \ac{nsclc} simulation.

\vspace{\baselineskip}
\noindent
Real histopathology images were sourced from public resources, including \ac{tcga} LUSC Collection~\cite{kirk2016tcga_lusc} and LUAD Collection~\cite{albertina2016tcga_luad}, and the \ac{dhmc} histology dataset~\cite{wei2019pathologist}, solely to assemble visual references for the development of the MIRA \ac{nsclc} simulation. Domain experts selected and annotated representative regions and extracted crops illustrating relevant tissue structures and appearances. The resulting visual references guided the specification and refinement of simulated tissue appearance. No real histopathology images were used to train any MIRA model. No source images were drawn from the test sets of any benchmark dataset used in this study.

\subsubsection{Tissue modeling and synthetic dataset generation}
\label{subsec:sim}

The MIRA lung simulation is a parametric tissue model that defines the overall tissue composition and the spatial relationships among all constituent structures and components, such as epithelial structures, stroma, vessels and inflammatory components. Expert-defined constraints under the supervision of a experienced lung pathologist (K.S.) and parameter ranges govern tissue configurations and their appearance. Parameters control morphological and visual variation, including cell density, nuclear size, tissue architecture, staining tone, scanner characteristics and artifacts. Images and corresponding class maps are generated from the same simulated scene, providing spatially aligned pixel-level labels without separate manual annotation of individual generated images. Development proceeded iteratively from normal tissue to pathological changes and cancer-associated architectures. Technical review assessed structural coherence and simulation failures, while medical experts evaluated morphological plausibility. Their feedback guided revisions to the tissue model, parameter ranges and class definitions. During this process, segmentation models were trained on intermediate synthetic datasets and applied to real images from the validation cohorts of NextGen, IGNITE, \ac{tcga} and \ac{dhmc}. Medical experts reviewed these inference results to assess whether the synthetic data adequately represented relevant tissue appearances and whether the models applied the intended decision boundaries consistently. This review identified appearances that required refinement or were missing from the simulation, as well as ambiguities in the simulated class definitions. The inference results were used solely to guide these revisions. No real histopathology images were used to train any model or update network weights at any stage of the study, including the intermediate development models. The iterative process concluded when experts judged the MIRA lung simulation and the inference results of the development models satisfactory. 

\vspace{\baselineskip}
\noindent
The finalized MIRA lung simulation was then used to generate the MIRA dataset by randomly sampling the parameters of the simulation within the expert-defined ranges. The MIRA dataset comprised \num{15000} images of \num{4096}$\,\times\,$\num{4096} pixels created at 40$\times$ magnification. Sampling was distributed across six morphological groups: healthy lung (\SI{45}{\percent}), adenocarcinoma (\SI{22.5}{\percent}), squamous cell carcinoma (\SI{22.5}{\percent}), necrosis (\SI{5}{\percent}), inflammation (\SI{3}{\percent}) and desmoplasia (\SI{2}{\percent}). The automatically derived labels covered background and the following 16 morphologic classes: connective tissue, fat tissue, alveolar tissue, cartilage, glands, bronchial epithelium, muscle, macrophages, blood vessels, blood, adenocarcinoma, tumor stroma, inflammation, necrosis, liquid, non-keratinizing squamous cell carcinoma, and keratinizing squamous cell carcinoma. For dataset creation, we used AWS g6.2xlarge Spot instances. Recorded sample generation times ranged from \num{1.5} to \num{6.1} seconds per image (including all relevant ground truth masks), with a mean of \num{3.61} seconds per image. Recorded cloud-computing expenditure was \$7.70.

\subsection{Dataset characterization}\label{subsec:distance-methods}
Dataset coverage was quantified using directional nearest-neighbor distances between features extracted with the OpenMidnight histopathology foundation model \cite{kaplan2025openmidnight}. Let \(S=\{s_i\}_{i=1}^{m}\) and \(T=\{t_j\}_{j=1}^{n}\) denote the source and reference sets of patches at a given magnification, and let \(f\) map each patch to its feature vector. At both \(10\times\) and \(20\times\) magnification, each source patch embedding was compared with all reference patch embeddings at the same magnification. For two nonzero embeddings \(u\) and \(v\), the cosine distance was defined as
\begin{equation}
\delta(u,v)=1-\frac{u^{\mathsf{T}}v}{\lVert u\rVert_2\lVert v\rVert_2}. 
    \label{eq:cosine-distance}
\end{equation}
For each source patch, we retained the minimum distance over the reference patches
\begin{equation}
    d_i(S\rightarrow T)=\min_{1\leq j\leq n}\delta\left(f(s_i),f(t_j)\right).
    \label{eq:nearest-neighbor-distance}
\end{equation}
Dataset-level feature distances were summarized by the arithmetic mean:
\begin{equation}
    \overline{d}_{S\rightarrow T}=\frac{1}{m}\sum_{i=1}^{m}d_i(S\rightarrow T).
    \label{eq:distance-summaries}
\end{equation}
For reporting, the mean nearest-neighbor distances were multiplied by \(10^4\). Lower values indicate that source patches have closer counterparts in the reference dataset on average within the selected feature space. Distances were evaluated in both directions because nearest-neighbor coverage is directional. Real-to-synthetic distances quantify how closely real images are represented by the synthetic dataset, whereas synthetic-to-real distances quantify how closely generated images are represented by a given real reference dataset. Real-to-real comparisons were included to provide a reference for variation between independently acquired clinical datasets. Differences in these distances may reflect variation in tissue morphology, acquisition characteristics, or dataset composition and were therefore interpreted only within the OpenMidnight feature space. Tile features were extracted using the released OpenMidnight ViT-G/14 teacher model (SophontAI/OpenMidnight, teacher\_checkpoint\_load.pt, Hugging Face revision 04399fc9). The exact number of patches extracted for each dataset and magnification is provided in the Extended Materials (Table~\ref{tab:dataset_patches}).

\vspace{\baselineskip}
\noindent
Features were extracted from non-overlapping \(224\times224\)-pixel patches at either \(10\times\) or \(20\times\) magnification. For datasets containing larger tissue regions, patch extraction was restricted to foreground tissue. No additional foreground selection was applied to datasets that already consisted of predefined regions of interest. Patches extending beyond the image boundary were excluded. Each patch was processed and normalized according to the OpenMidnight pre-processing procedure described by Kaplan et al. \cite{kaplan2025openmidnight} and represented by a 1,536-dimensional feature vector. For \ac{cptac}, the number of embedded patches was restricted to reduce computational requirements. A maximum of 250 foreground patches was randomly sampled from each slide and embedded using the same procedure. This sampling depth was chosen to approximately match the number of patches obtained from a MIRA image at \(10\times\) magnification.

\subsection{Real datasets}\label{sec:data}
The MIRA segmentation model presented in this study was trained exclusively on synthetic images generated by the MIRA lung simulation described above. Real datasets served as sources of visual references for development of the MIRA lung simulation or as validation cohorts for different tasks. No real images were used to update the segmentation model's network weights.

\subsubsection{Simulation reference datasets}
Two \ac{wsi} datasets were used to select visual references for the development of the MIRA lung simulation. The TCGA lung cancer collections comprise the TCGA-LUAD~\cite{albertina2016tcga_luad} and TCGA-LUSC~\cite{kirk2016tcga_lusc} projects, representing lung adenocarcinoma and lung squamous cell carcinoma, respectively. The lung cancer dataset from \ac{dhmc}~\cite{wei2019pathologist} comprises 143 \ac{he}-stained, formalin-fixed paraffin-embedded whole-slide images of lung adenocarcinoma. Slides were scanned using an Aperio AT2 scanner at 20$\times$ or 40$\times$ magnification. Each slide was assigned a predominant growth pattern by consensus of three pathologists, covering lepidic, acinar, papillary, micropapillary and solid patterns. Selected regions from these resources were used solely to assemble expert-curated visual references for simulation development.

\subsubsection{Segmentation datasets and annotation harmonization}
\label{sec:segmentation_datasets}
Two real histopathology datasets were employed in the segmentation experiments. The \ac{he} tissue segmentation dataset from IGNITE~\cite{spronck2026tissue} includes material from Radboud University Medical Center (RUMC) and Sacro Cuore Don Calabria Hospital, supplemented with \ac{tcga} lung adenocarcinoma and squamous cell carcinoma cases. The original IGNITE datasets included patches from primary lung tumors, as well as lung metastases in liver, bone, brain, and adrenal glands. For our study, we only included samples originating from the lung, yielding 327 images from 66 patients, with a mean of 4.95 images per patient. Of these images, 265 originated from RUMC and 62 from \ac{tcga}. The included images covered 182 adenocarcinomas, 141 squamous cell carcinomas and 4 adenosquamous carcinomas. By specimen type, 284 images were derived from surgical resections and 43 from biopsies. Images were acquired using three whole-slide scanners: the Pannoramic 1000 (3DHistech, $n=152$), the Pannoramic 250 Flash II (3DHistech, $n=113$) and the Leica Aperio ScanScope CS ($n=62$), introducing variation in scanning and staining conditions. The documented image resolution was \qty{0.5}{\micro\meter\per\pixel}, corresponding to approximately 20$\times$ magnification. Annotations cover 16 tissue classes. Each sample contains a densely annotated central \ac{roi} within a larger contextual region (see \cref{fig:figure-5}).

\vspace{\baselineskip}
\noindent
The UKK L1 SEGM subset of the NextGen~\cite{kludt2024next} dataset comprised \num{2000} patches from 40 \acp{wsi}, each representing a different patient, including 20 patients with \ac{luad} and 20 with \ac{lusc}. Slides were digitized using a Leica Aperio GT450 scanner at 40$\times$ magnification, and \num{512}$\,\times\,$\num{512}-pixel patches were extracted at 10$\times$ magnification. Expert annotations covered selected regions and tissue classes, including tumor, stroma, benign lung tissue, cartilage, bronchial structures and inflammatory components. Many patches were only partially annotated. The NextGen version available for this study included the test partition but lacked patch-to-patient identifiers as the patch to WSI mapping was unavailable. Consequently, patient-level splits could not be established to prevent data leakage between partitions, and no in-domain evaluation was performed on NextGen. Instead, NextGen images were used to validate models trained on IGNITE and MIRA and to train a separate segmentation model for out-of-domain evaluation on IGNITE.

\vspace{\baselineskip}
\noindent
The datasets differed in their class definitions and annotation granularity. To enable comparison, semantically related labels were grouped into shared evaluation categories (see Supp. Fig.~\ref{supp:figure-7-class-harominzation}). Stromal components were combined into a stroma category, while bronchial structures and associated glands were grouped under bronchus. Classes without a consistent correspondence across datasets, including mucus or plasma, were excluded from the respective comparisons. The resulting mapping comprised eleven evaluation classes. Evaluation was restricted to compatible classes and annotated pixels. 

\subsubsection{Cancer subtyping datasets}\label{sec:methods-subtyping}
For the cancer subtyping experiment, a subset of \ac{cptac} was used, comprising 584 whole-slide images from 120 patients sampled from \ac{cptac}-LUAD~\cite{CPTAC_LUAD_2018} and \ac{cptac}-LSCC~\cite{CPTAC_LSCC_2018}. The development cohort included 90 patients (46 \ac{luad} and 44 \ac{lusc}) and was used for fivefold cross-validation, with 72 patients assigned to training and 18 to validation in each fold. The remaining 30 patients (15 \ac{luad} and 15 \ac{lusc}) formed an independent held-out test cohort. All slides belonging to a patient remained in the same partition. Patients were selected to achieve an approximately balanced distribution of diagnostic classes within the development and test cohorts, without considering individual slide characteristics.

\subsubsection{Clinical validation cohort}
To assess our segmentation algorithm in a clinically relevant setting, we applied it to the inter-observer cohort reported in the Re-GraDE study by Steinestel et al.~\cite{elsner2025current, steinestel2026limited}. The analysis included 20 cases of resected primary lung tumor and 10 cases of regional lymph node metastases. For each included case, an \ac{he}  whole-slide image of a representative post-treatment section and \acf{rvt} estimates from up to 30 thoracic pathologists were available. Because not all observers provided a score for every case, the dataset comprised 893 individual \ac{rvt} assessments. Complete ratings from all 30 observers were available for 23 of the 30 cases.

\subsection{Segmentation network training and inference}\label{subsec:network}
The MIRA dataset was used to train a patch-based multi-class semantic segmentation model. It was based on a U-Net architecture \cite{ronneberger2015u} implemented with segmentation\_models\_pytorch~\cite{iakubovskii2019, xie2021segformer}, using a MixVisionTransformer-B2 (MiT-B2) encoder~\cite{yu2023mix} initialized with ImageNet-pretrained~\cite{deng2009imagenet} weights. Training was performed on image patches of size \num{1024}$\,\times\,$\num{1024} pixels sampled at multiple spatial scales corresponding to approximately 40$\times$, 20$\times$, and 10$\times$ magnification (sampling probabilities \num{0.25}, \num{0.5}, and \num{0.25}, respectively). A mini-batch size of 8 was used with gradient accumulation over 4 steps, corresponding to an effective batch size of 32, for up to \num{100} epochs. Training data augmentation followed the histopathology augmentation strategy of Tellez et al.~\cite{tellez2019quantifying}, including random 90$^\circ$ rotations, horizontal and vertical flips, brightness and contrast perturbations, gamma augmentation, hue and saturation shifts, Gaussian noise, and image compression. In addition, CutMix-based \cite{yun2019cutmix} segmentation augmentation was applied with probability 0.66 by mixing pairs of patches using rectangular, diagonal, or smooth polygonal regions while preserving spatial alignment between images and masks. Input images were converted to floating point, normalized using ImageNet mean and standard deviation, and converted to tensors. Optimization was carried out with AdamW~\cite{loshchilov2017decoupled} using differential learning rates for encoder and decoder parameters (\num{2e-5} and \num{5e-4}, respectively) and a weight decay of \num{1e-4}. Gradient clipping with a maximum norm of \num{1.0} was applied for training stability. The learning rate was scheduled using a warmup-cosine strategy with five warmup steps followed by cosine decay over the remaining epochs. The loss function was defined as an equally weighted combination of Dice loss and cross-entropy loss. For the cross-entropy term, label smoothing (\num{0.05}) and class-specific weighting were applied, and invalid or unlabeled pixels were excluded from loss computation.

\vspace{\baselineskip}
\noindent
Each segmentation training run used one NVIDIA L40S GPU on an AWS \texttt{g6e.4xlarge} instance. Training took approximately 9~h 24~min for MIRA, 8~h 51~min for the IGNITE baseline, and 1~h 6~min for the NextGen baseline. These wall-clock times exclude instance setup and final testing. The runs used Python 3.11.14, PyTorch 2.11.0 (CUDA 12.8 build), Lightning 2.6.1, MONAI 1.5.2, Hydra 1.3.2, and \texttt{segmentation\_models\_pytorch} 0.5.0. For the segmentation comparisons, we used the MIRA checkpoint saved at the end of training (\texttt{lung-v32-last.ckpt}).

\vspace{\baselineskip}
\noindent
During validation and testing, patch-wise predictions were generated using the MONAI sliding-window inference~\cite{cardoso2022monai}, with \num{1024}$\,\times\,$\num{1024}-pixel windows, \qty{25}{\percent} overlap, and Gaussian weighting to reduce boundary artifacts. For \ac{wsi} inference, slides were processed on a regular grid with the same overlap. A value-range- and texture-based tissue filter excluded non-informative background regions before inference, and predictions from overlapping windows were merged by Gaussian-weighted accumulation to reduce seam artifacts. \ac{wsi} inference was performed at spatial scales of 2.0 and 4.0, corresponding approximately to 20$\times$ and 10$\times$ magnification, respectively. The predictions from both scales were combined with equal weighting. Because the NextGen dataset comprises \num{512}$\,\times\,$\num{512}-pixel patches at 10$\times$ magnification only, inference on this dataset was restricted to the 10$\times$ scale.

\subsection{Task-specific evaluation}
The trained model was evaluated for different downstream tasks, including fine-grained tissue segmentation and lung cancer subtyping. To assess its applicability to a clinically relevant assessment task, we evaluated the model for tumor regression assessment in \ac{nsclc} patients after neoadjuvant chemoimmunotherapy .

\subsubsection{Segmentation generalization experiments}
For the held-out IGNITE benchmark, the real-data model was trained using the official IGNITE lung training partition. Following the fold assignments provided by the original IGNITE dataset authors, 47 images assigned to fold 0 were reserved for validation, and the remaining 183 images were used for training. The checkpoint with the best validation performance was selected and evaluated on the official held-out IGNITE lung test partition of 97 images.

\vspace{\baselineskip}
\noindent
Conversely, the NextGen model was trained using the only publicly accessible subset of the original NextGen dataset, namely its official test partition comprising 2,000 patches. We randomly reserved 400 patches (20\,\%) for validation and trained the model on the remaining 1,600 patches. The validation-selected checkpoint was evaluated on the full IGNITE lung cohort of 327 images. Similarly, the IGNITE-trained real-data model was additionally evaluated on all 2,000 NextGen patches.

\vspace{\baselineskip}
\noindent
All real-data models used the same network architecture and training framework as the MIRA segmentation model, allowing differences in performance to be compared within a common model configuration. In both comparisons, the MIRA segmentation model was evaluated on the same target images without target-domain fine-tuning. To avoid model selection based on performance on the synthetic training distribution, the MIRA model was evaluated using the final checkpoint after training convergence, rather than a synthetic-validation-selected checkpoint. Evaluation was restricted to compatible annotation classes and annotated pixels after label harmonization as described in \cref{sec:segmentation_datasets}.

\subsubsection{Lung cancer subtype classification}\label{sec:methods-subtyping-method}
For lung cancer subtyping, the encoders of the segmentation models trained on MIRA, IGNITE and NextGen were used as frozen feature extractors, with an ImageNet-pretrained MixVisionTransformer-B2 (MiT-B2) encoder serving as a baseline. Feature extraction and \ac{mil} followed the framework described by Neidlinger et al.~\cite{neidlinger2025benchmarking}, using its standard ViT-MIL implementation. For each encoder, global average pooling over the spatial dimensions of the final feature map yielded a 512-dimensional tile embedding. The MIRA, IGNITE and ImageNet encoders processed \(1024\times1024\)-pixel tiles extracted at \(20\times\) magnification. The NextGen encoder processed \(512\times512\)-pixel tiles at \(10\times\) magnification to match its segmentation training data. Input images were scaled to \([0,1]\) and normalized using ImageNet channel means and standard deviations.

\vspace{\baselineskip}
\noindent
\Ac{mil} bags were constructed at the patient level by pooling tile embeddings from all slides belonging to each patient. During training, up to 512 embeddings were randomly sampled without replacement at each training access, using a global random seed of 42. Bags containing fewer than 512 embeddings were padded with zero vectors, which were not masked during attention calculations, consistent with the default procedure of the pipeline proposed in \cite{neidlinger2025benchmarking}. This affected 17 of the 90 development patients, with a minimum of 114 tiles per patient before padding. During validation and testing, all available tile embeddings from each patient were processed jointly without a fixed bag size. Diagnostic labels were assigned at the patient level.

\vspace{\baselineskip}
\noindent
The \ac{mil} classifier comprised a two-layer vision transformer with a model dimension of 512, a feed-forward dimension of 512 and eight attention heads. Models were trained for up to 30 epochs with a batch size of 16 using AdamW with a weight decay of 0.01. Class-weighted cross-entropy was used, with inverse-frequency weights calculated within each training fold and normalized to sum to one. A batch-wise one-cycle learning-rate schedule increased the learning rate from \(4\times10^{-6}\) to \(1\times10^{-4}\) over the first 30\,\% of training, followed by cosine annealing to \(4\times10^{-10}\). For each encoder, the checkpoint with the lowest validation loss from each fold was selected, and the resulting five \ac{mil} classifiers were evaluated separately on the same held-out test cohort.

\subsubsection{Residual viable tumor quantification}
The \ac{rvt} was directly derived from the tissue segmentation produced by the segmentation models trained on real and synthetic data. For each patient, all model output classes representing tumor-associated tissue, \ie, adenocarcinoma, keratinizing, and non-keratinizing squamous cell carcinoma, were combined to define viable tumor area. The \ac{rvt} was assessed in manually delineated tumor-beds, \ie, the sample area containing only tumor, fibrosis and necrosis following the recommendations by the IASLC~\cite{travis2020iaslc}. Tumor beds were annotated by a domain expert and subsequently verified by an experienced pulmonary pathologist (K.S.). The \ac{rvt} was calculated as 

\begin{equation}
    \mathrm{RVT}=100\,\frac{A_{\mathrm{tumor}}}{A_{\mathrm{tumorbed}}},
\end{equation}

\noindent where $A_{\mathrm{tumor}}$ denotes the total area assigned to tumor-associated classes and $A_{\mathrm{tumorbed}}$ the total tissue area
of the tumor bed. For each case, the MIRA-derived \ac{rvt} estimates were compared with the algorithmic estimates derived from the segmentation models trained on real lung datasets (IGNITE and NextGen) and the median of the available pathologist assessments.

\subsection{Statistical analysis}
We report Global Dice and class-specific Dice scores~\cite{dice1945measures} for the harmonized evaluation labels. Global Dice pools pixel counts across all evaluated images and foreground classes. Let \(F\) denote the set of foreground classes, and let \(\mathrm{TP}_c\), \(\mathrm{FP}_c\), and \(\mathrm{FN}_c\) denote the true-positive, false-positive, and false-negative pixel counts for class \(c\), computed over pixels with valid reference labels. Global Dice was calculated as

\begin{equation}
D = \frac{2\mathrm{TP}}{2\mathrm{TP} + \mathrm{FP} + \mathrm{FN}}
\end{equation}

\noindent Misclassifications between foreground and background contributed to the corresponding foreground class counts. For each reported class \(c\), we pooled the same pixel counts across the evaluation set and calculated $D_c$ as

\begin{equation}
D_c = \frac{2\mathrm{TP}_c}{2\mathrm{TP}_c + \mathrm{FP}_c + \mathrm{FN}_c}.
\end{equation}

\noindent Classes without a corresponding output in a comparison are marked n.a. Global Dice and class-specific Dice scores are reported as point estimates for each model and evaluation set, based on a single trained checkpoint per model. The nearest-neighbor summaries are defined in \cref{eq:distance-summaries}.

\vspace{\baselineskip}
\noindent
For lung cancer subtyping, performance was evaluated using fivefold cross-validation with patient-level splits. Macro-F1 score, balanced accuracy and AUROC were calculated for each fold and are reported as the mean \(\pm\) standard deviation across folds. Where a threshold was required to derive a subtype label from tissue composition, it was selected using the corresponding training folds only.

\vspace{\baselineskip}
\noindent
For \ac{rvt}, we summarized differences between algorithmic estimates and pathologist assessments using the mean signed difference and mean absolute error. Pearson's correlation quantified the linear association between the estimates and assessments. We summarized inter-observer agreement using Krippendorff's alpha~\cite{hayes2007answering} across all available ratings. Confidence intervals for the \ac{rvt} analysis were estimated from 10,000 case-level bootstrap~\cite{efron1992bootstrap} resamples.

\clearpage
\backmatter

\bmhead{Data availability}
The synthetic MIRA dataset used for model training is currently not deposited in a public repository. The Re-GraDE dataset is likewise not publicly available, but access to digitized slides can be provided by the authors upon reasonable request. All other datasets used in this study are available from their original repositories. The NextGen manually annotated dataset is available through Zenodo (record 12818382; doi:10.5281/zenodo.12818382), and the IGNITE dataset through Zenodo (record 17735903; doi:10.5281/zenodo.17735903). CPTAC-LUAD and CPTAC-LSCC histopathology whole-slide images are available through The Cancer Imaging Archive (TCIA; doi:10.7937/K9/TCIA.2018.PAT12TBS and doi:10.7937/K9/TCIA.2018.6EMUB5L2, respectively). TCGA-LUAD and TCGA-LUSC diagnostic slide images are available through the NCI Genomic Data Commons (GDC). Dartmouth-Hitchcock Medical Center (DHMC) lung cancer histology dataset is available from the BMIRDS dataset portal. NextGen, IGNITE, \ac{cptac} histopathology images, and TCGA diagnostic slide images can be accessed without prior account registration. Access to the DHMC dataset requires submission of a short access form, after which time-limited download links are provided by email. Controlled-access GDC or TCIA data require additional authorization, but such data were not used in this study. 

\bmhead{Code availability}
Machine-learning experiments were implemented using the publicly available Lightning-Hydra Template (https://github.com/ashleve/lightning-hydra-template), with proprietary adaptations developed by MIRA vision microscopy GmbH. The public template is available through the linked repository; the proprietary adaptations are not included in that repository.

\bmhead{Use of AI-assisted tools}
During preparation of this manuscript, the authors used an OpenAI and Anthropic large language model for language editing and proofreading. All suggested changes were reviewed and revised as appropriate by the authors, who take full responsibility for the accuracy, integrity and final content of the manuscript.

\bmhead{Acknowledgment}
CPTAC LUAD and LUSC data used in this publication were generated by the National Cancer Institute Clinical Proteomic Tumor Analysis Consortium (CPTAC).

\bmhead{Author contributions}
L.M. developed the original concept for the parameterized tissue-simulation approach and supervised the technical development, machine-learning experiments and overall project execution. M.Ö. implemented the machine-learning pipeline and supporting frameworks, generated the synthetic dataset on AWS, coordinated technical feedback for simulation development, and contributed to manuscript writing. J.T. and D.T. developed the MIRA lung simulation. J.G. performed the feature-space analyses and lung cancer subtyping experiments and contributed to manuscript writing. J.S. and V.V. coordinated the medical-information collection and provided medical feedback during simulation development. E.W. and J.K.B. compiled the medical-information collection used to guide simulation development. K.S. provided pathology expertise for explicit rules and parameters governing tissue architecture, cellular morphology and tumor-associated growth patterns, evaluated intermediate simulations and qualitative inference results. K.S. and F.E. provided the Re-GraDE study material. A.M. provided scientific advice and supervision. F.W. contributed to machine-learning implementation and training, performed and analyzed the segmentation inference experiments and Re-GraDE analysis, coordinated interpretation of results with clinical collaborators, and drafted the manuscript. All authors reviewed and approved the final manuscript.

\bmhead{Competing interests}
K.S., D.T. and A.M. serve as consultants for MIRA Vision Microscopy GmbH. L.M. is founder of MIRA Vision Microscopy GmbH. 

\bmhead{Ethics and consent}
No new human participants were recruited and no new patient samples were collected for this study. We used publicly available, de-identified histopathology datasets and de-identified material from the previously published Re-GraDE cohort. Collection and use of the Re-GraDE cohort were conducted under the ethics approval and consent procedures reported in the original study~\cite{steinestel2026limited}. The present work involved secondary analysis of de-identified histopathology images and did not involve access to patient-identifying information.

\clearpage
\bibliography{mira-bib}

\newpage
\section*{Supplementary Data}\label{secA1}
\setcounter{figure}{0}
\renewcommand{\thefigure}{\arabic{figure}}
\renewcommand{\theHfigure}{Supp.\arabic{figure}}
\renewcommand{\figurename}{Supp. Fig.}

\setcounter{table}{0}
\renewcommand{\thetable}{\arabic{table}}
\renewcommand{\theHtable}{Supp.\arabic{table}}
\renewcommand{\tablename}{Supp. Table}

\begin{table}[!ht]
    \centering
    \begin{tabular*}{1.0\textwidth}{@{\extracolsep{\fill}}lcc@{}}
        \hline
        Dataset & Magnification & Number of patches (224 x 224 pixels) \\
        \hline
        MIRA     & $10\times$ & 240,000   \\
        MIRA     & $20\times$ & 1,215,000 \\
        IGNITE   & $10\times$ & 7,335     \\
        IGNITE   & $20\times$ & 31,579    \\
        NextGen  & $10\times$ & 8,000     \\
        Regreade & $20\times$ & 800,526   \\
        CPTAC    & $20\times$ & 248,880   \\
        \hline
    \end{tabular*}
    \caption{Number of image patches per dataset and magnification used for dataset coverage experiments. All patches were extracted at a size of $224 \times 224$ pixels with no overlap. Patches extending beyond image boundaries were excluded for MIRA, IGNITE and NextGen. CPTAC counts represent a random subset of 255 patches per slide.}
    \label{tab:dataset_patches}
\end{table}

\begin{figure}[!ht]
    \centering
    \includegraphics[width=0.9\textwidth]{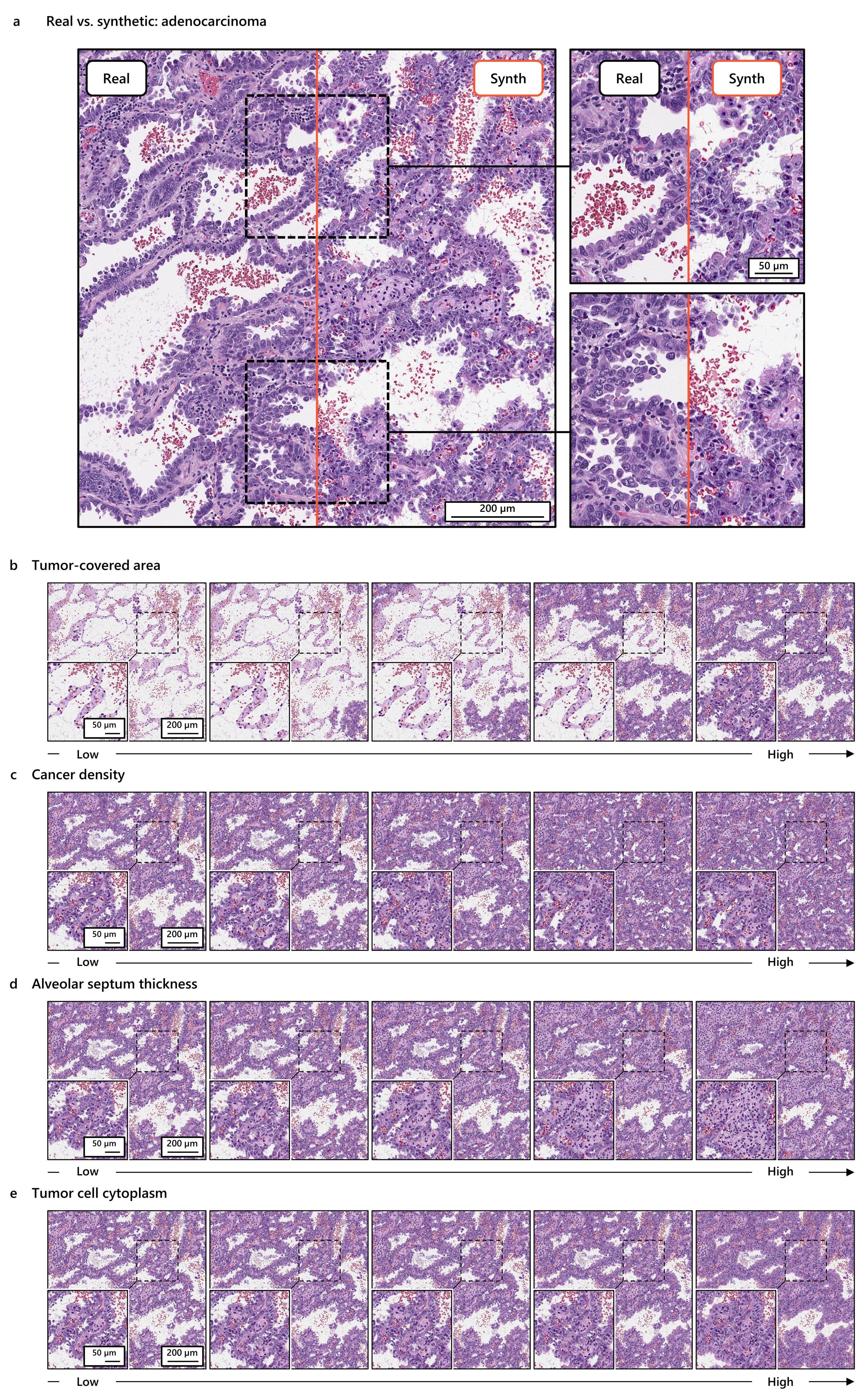}
    \caption{\textbf{Morphological detail and controlled variation in synthetic lung histopathology.}
\textbf{a} Real (left) and synthetic (right) lepidic adenocarcinoma, with
enlargements of the boxed regions.
\textbf{b} Parameterized variation in tumor-covered area.
\textbf{c} Cancer density.
\textbf{d} Alveolar septum thickness variation.
\textbf{e} Tumor cell cytoplasm size variation.
Scale bars, 200\,\(\mu\)m (overview) and
50\,\(\mu\)m (crops).}
    \label{supp:figure-1-LUAD}
\end{figure}

\begin{figure}[!ht]
    \centering
    \includegraphics[width=0.9\textwidth]{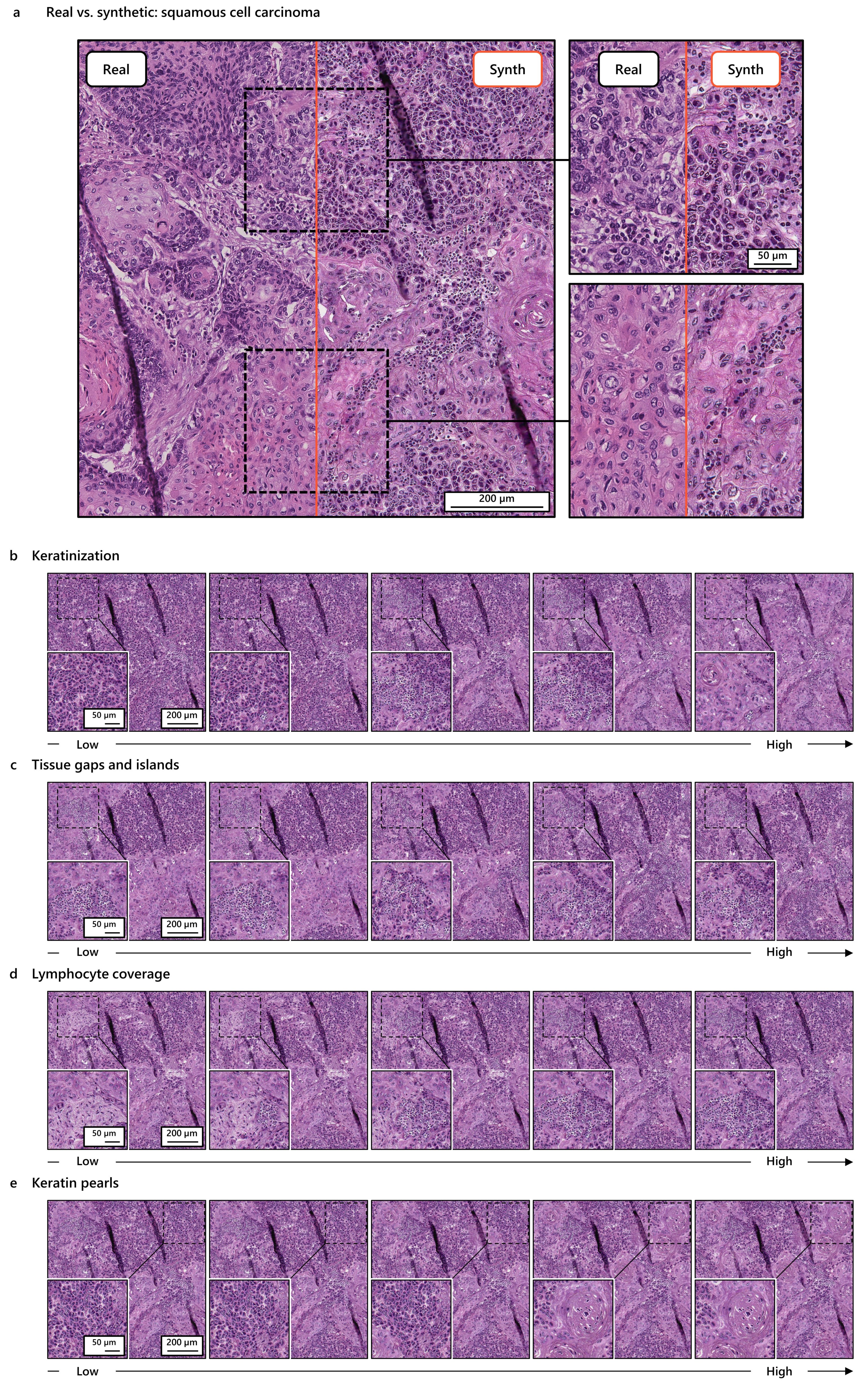}
    \caption{\textbf{Morphological detail and controlled variation in synthetic lung histopathology.}
\textbf{a} Real (left) and synthetic (right) squamous cell carcinoma, with
enlargements of the boxed regions.
\textbf{b} Parameterized variation of keratinization.
\textbf{c} Tissue gaps and island variation.
\textbf{d} Lymphocyte coverage intensity.
\textbf{e} Keratin pearl variation.
Scale bars, 200\,\(\mu\)m (overview) and
50\,\(\mu\)m (crops).}
    \label{supp:figure-2-LUSC}
\end{figure}

\begin{figure}[!ht]
    \centering
    \includegraphics[width=0.9\textwidth]{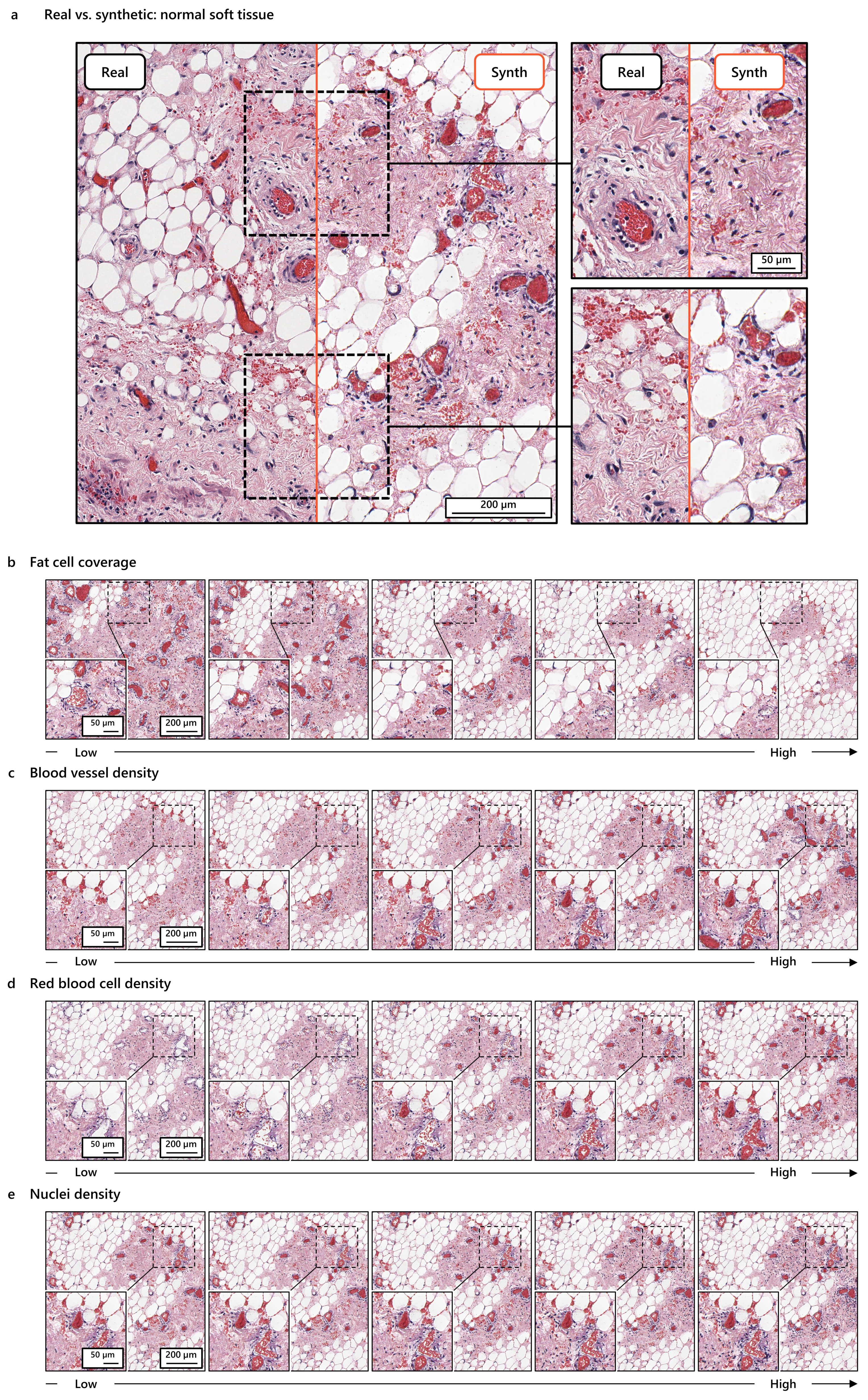}
    \caption{\textbf{Morphological detail and controlled variation in soft tissue.}
\textbf{a} Real (left) and synthetic (right) normal / healthy soft tissue, with
enlargements of the boxed regions.
\textbf{b} Parameterized fat cell coverage.
\textbf{c} Blood vessel density variation.
\textbf{d} Red blood cell density variation.
\textbf{e} Nuclei density variation.
Scale bars, 200\,\(\mu\)m (overview) and
50\,\(\mu\)m (crops).}
    \label{supp:figure-3-normal}
\end{figure}

\begin{figure}[!ht]
    \centering
    \includegraphics[width=0.9\textwidth]{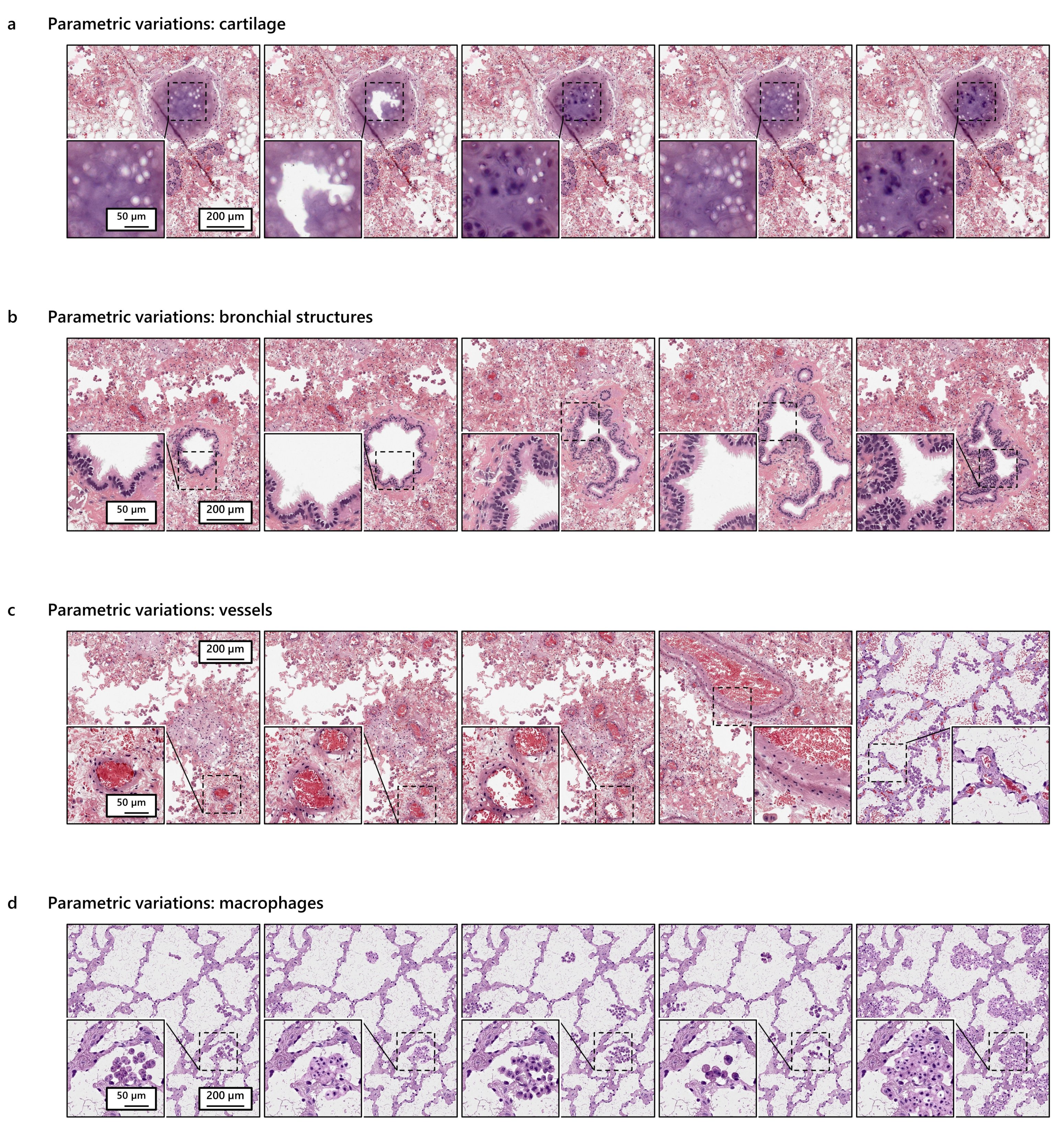}
    \caption{\textbf{Synthetic examples for tissue variation: cartilage, bronchial structures, blood vessels and macrophages.}
\textbf{a} Examples for tissue variations for cartilage.
\textbf{b} Examples for tissue variations for bronchial structures.
\textbf{c} Examples for tissue variations for blood vessels.
\textbf{d} Examples for tissue variations for macrophages.
Scale bars, 200\,\(\mu\)m and 50\,\(\mu\)m (crops).}
    \label{supp:figure-4-parametric-variations-1}
\end{figure}

\begin{figure}[!ht]
    \centering
    \includegraphics[width=0.9\textwidth]{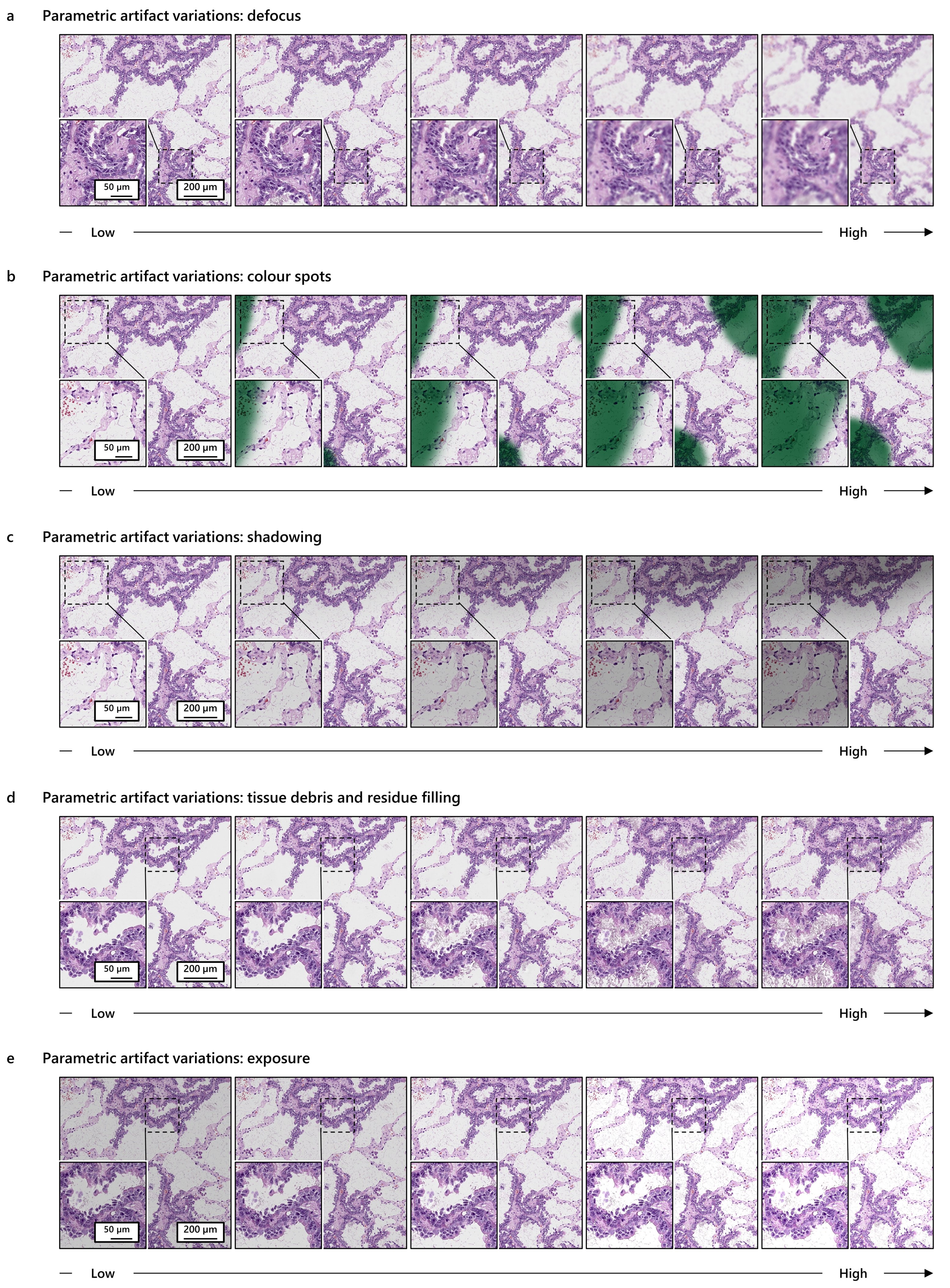}
    \caption{\textbf{Synthetic examples for artifact variations related to sample preparation and image acquisition: de-focus, color spots, image shadowing, tissue debris and residue filling and exposure.}
\textbf{a} Examples for artifact variations for defocus.
\textbf{b} Examples for artifact variations for color spots / markers.
\textbf{c} Examples for artifact variations for shadowing.
\textbf{d} Examples for artifact variations for tissue debris and residue filling.
\textbf{e} Examples for artifact variations for exposure.
Scale bars, 200\,\(\mu\)m and 50\,\(\mu\)m (crops).}
    \label{supp:figure-5-parametric-variations-2}
\end{figure}

\begin{figure}[!ht]
    \centering
    \includegraphics[width=0.9\textwidth]{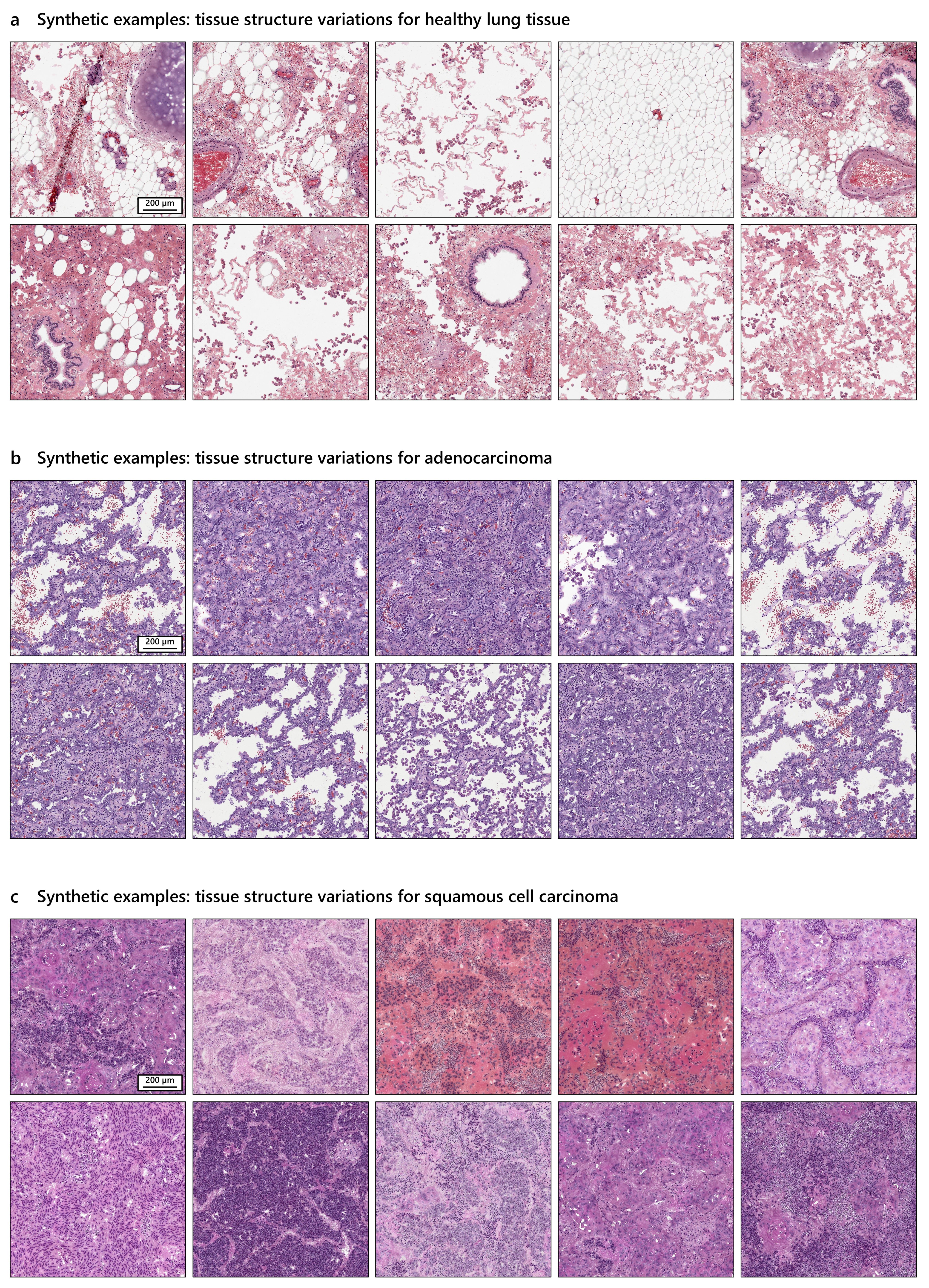}
    \caption{\textbf{Synthetic examples for tissue variation: normal lung tissue, LUAD and LUSC.}
\textbf{a} Examples for tissue variations for normal / healthy lung tissue.
\textbf{b} Examples for tissue variations for adenocarcinoma.
\textbf{c} Examples for tissue variations for squamous cell carcinoma.
Scale bars, 200\,\(\mu\)m.}
    \label{supp:figure-6-parametric-examples}
\end{figure}

\begin{figure}[!ht]
    \centering
    \includegraphics[width=0.9\textwidth]{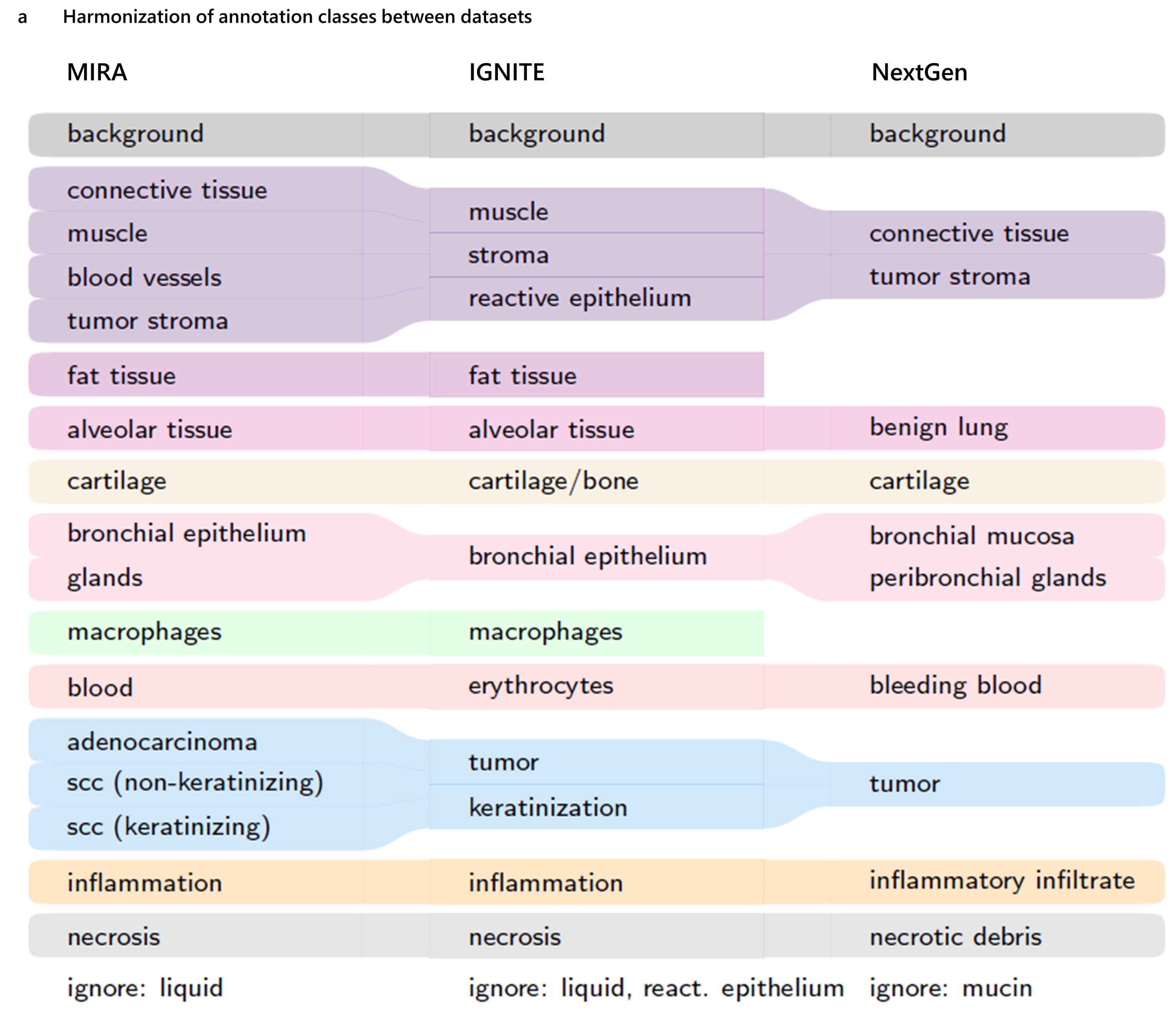}
    \caption{\textbf{Harmonization of annotation classes between the MIRA, IGNITE and NextGen datasets.}}
    \label{supp:figure-7-class-harominzation}
\end{figure}

\begin{figure}[!ht]
    \centering
    \includegraphics[width=0.9\textwidth]{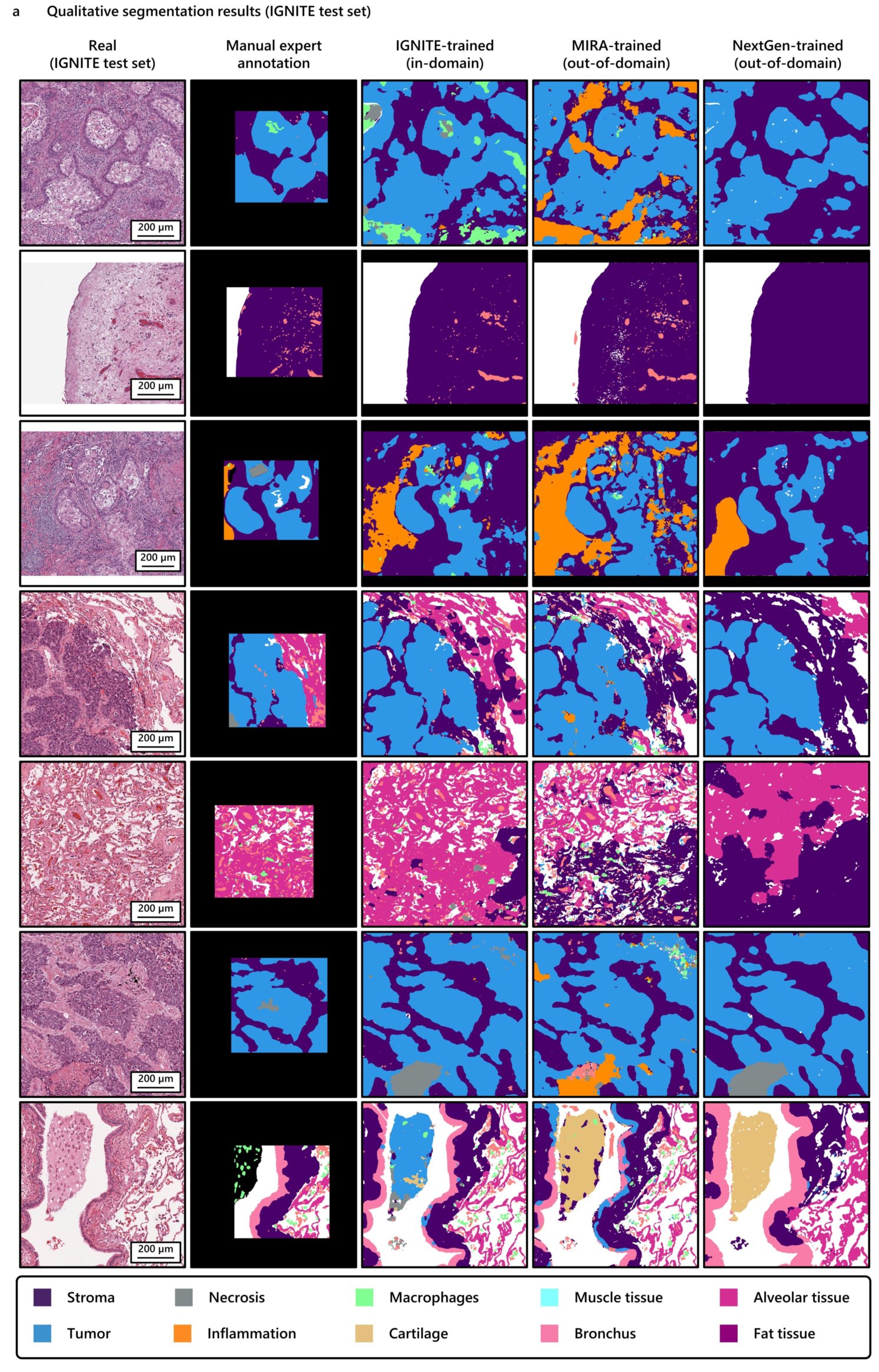}
    \caption{\textbf{Additional qualitative results on IGNITE lung test images with reference annotations and predictions from models trained on IGNITE, synthetic MIRA images or NextGen.}
 IGNITE test images, manual reference annotations and predictions
from IGNITE-trained, MIRA-trained and NextGen-trained models.
Black regions in the reference panels indicate areas without annotations. Scale bars, 200\,\(\mu\)m.}
    \label{supp:figure-8-qualitative-IGNITE-1}
\end{figure}

\begin{figure}[!ht]
    \centering
    \includegraphics[width=0.9\textwidth]{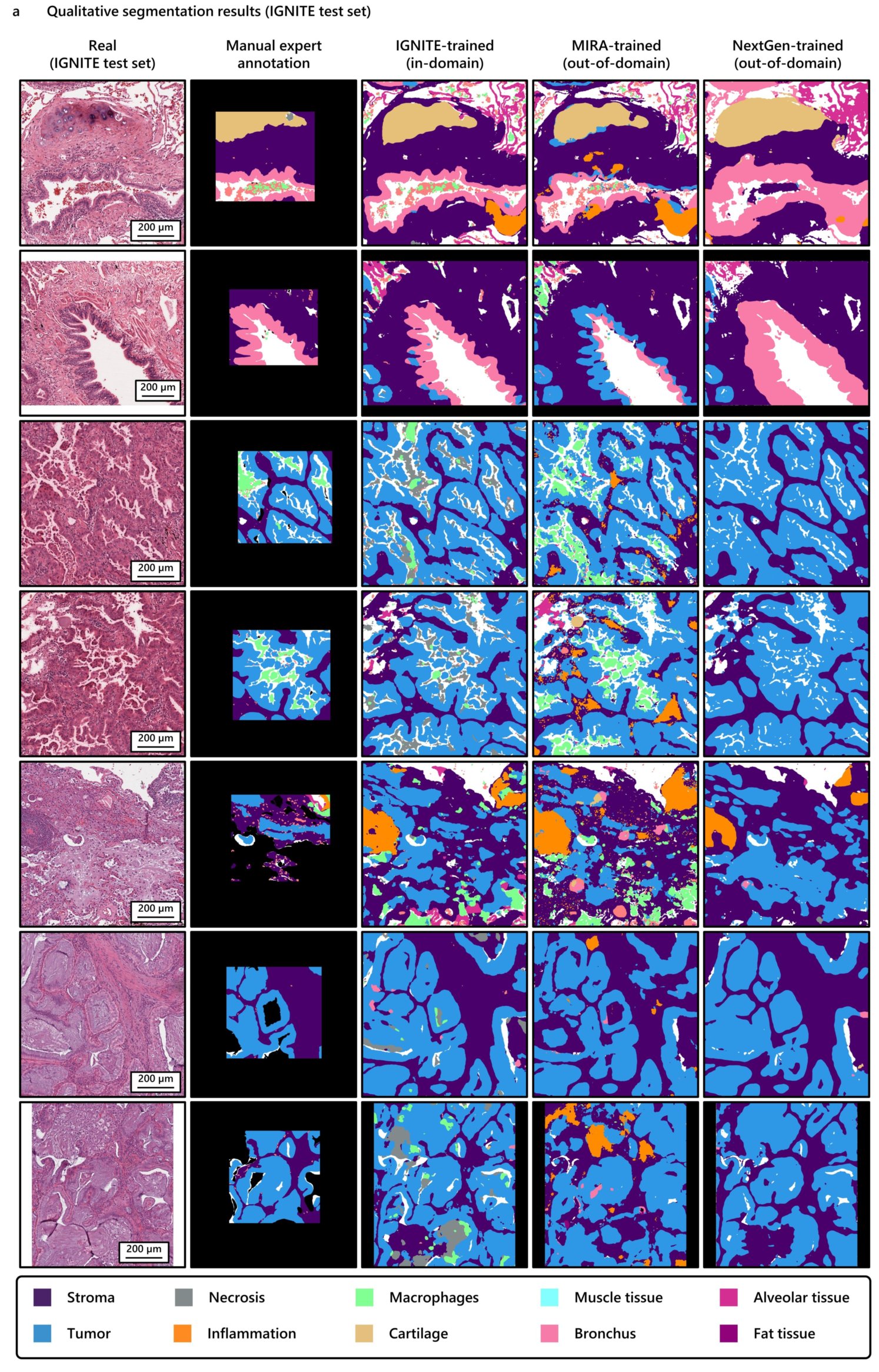}
    \caption{\textbf{Additional qualitative results on IGNITE lung test images with reference annotations and predictions from models trained on IGNITE, synthetic MIRA images or NextGen.}
 IGNITE test images, manual reference annotations and predictions
from IGNITE-trained, MIRA-trained and NextGen-trained models.
Black regions in the reference panels indicate areas without annotations. Scale bars, 200\,\(\mu\)m.}
    \label{supp:figure-9-qualitative-IGNITE-2}
\end{figure}

\begin{figure}[!ht]
    \centering
    \includegraphics[width=0.9\textwidth]{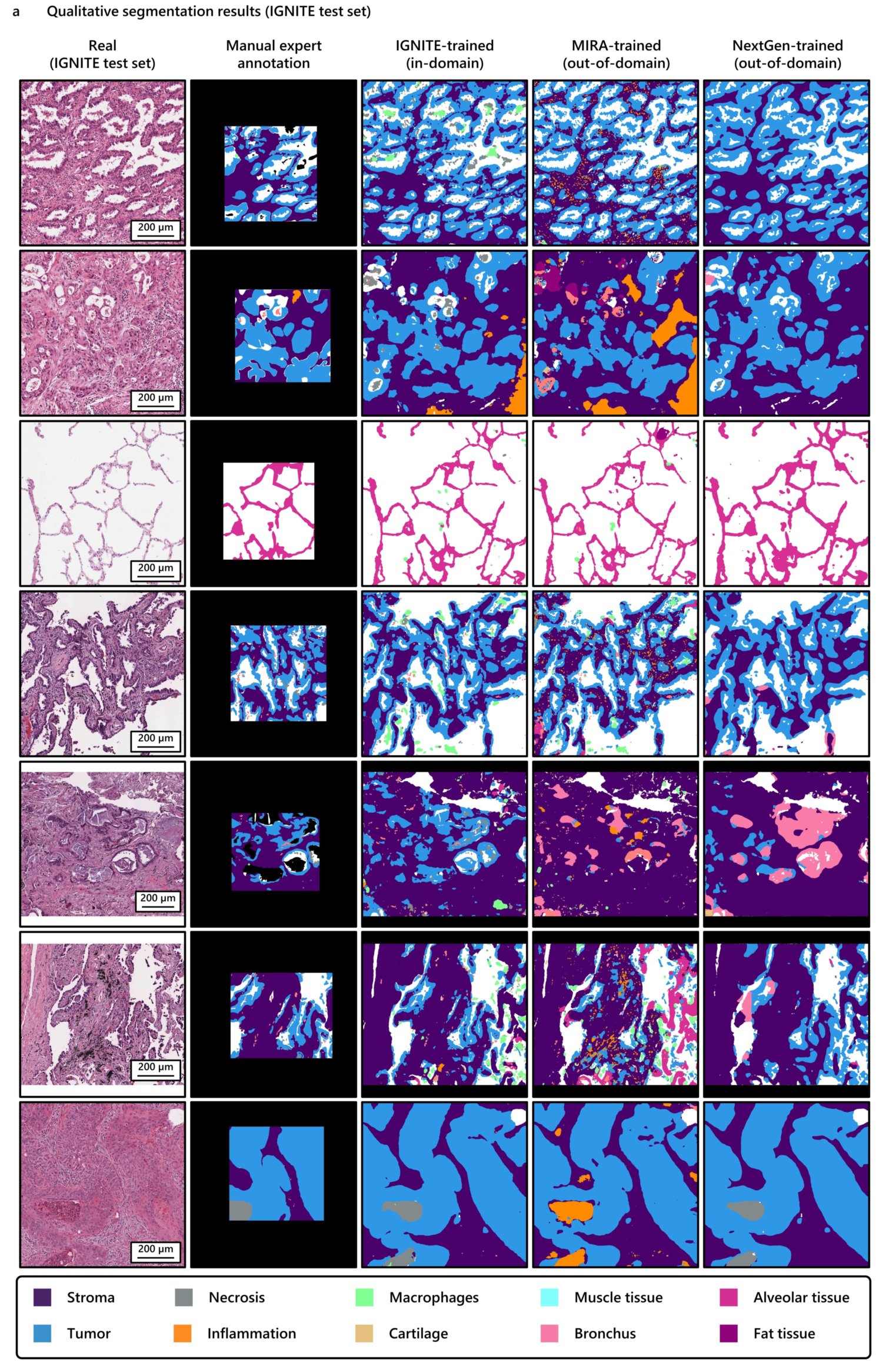}
    \caption{\textbf{Additional qualitative results on IGNITE lung test images with reference annotations and predictions from models trained on IGNITE, synthetic MIRA images or NextGen.}
 IGNITE test images, manual reference annotations and predictions
from IGNITE-trained, MIRA-trained and NextGen-trained models.
Black regions in the reference panels indicate areas without annotations. Scale bars, 200\,\(\mu\)m.}
    \label{supp:figure-10-qualitative-IGNITE-3}
\end{figure}

\begin{figure}[!ht]
    \centering
    \includegraphics[width=0.9\textwidth]{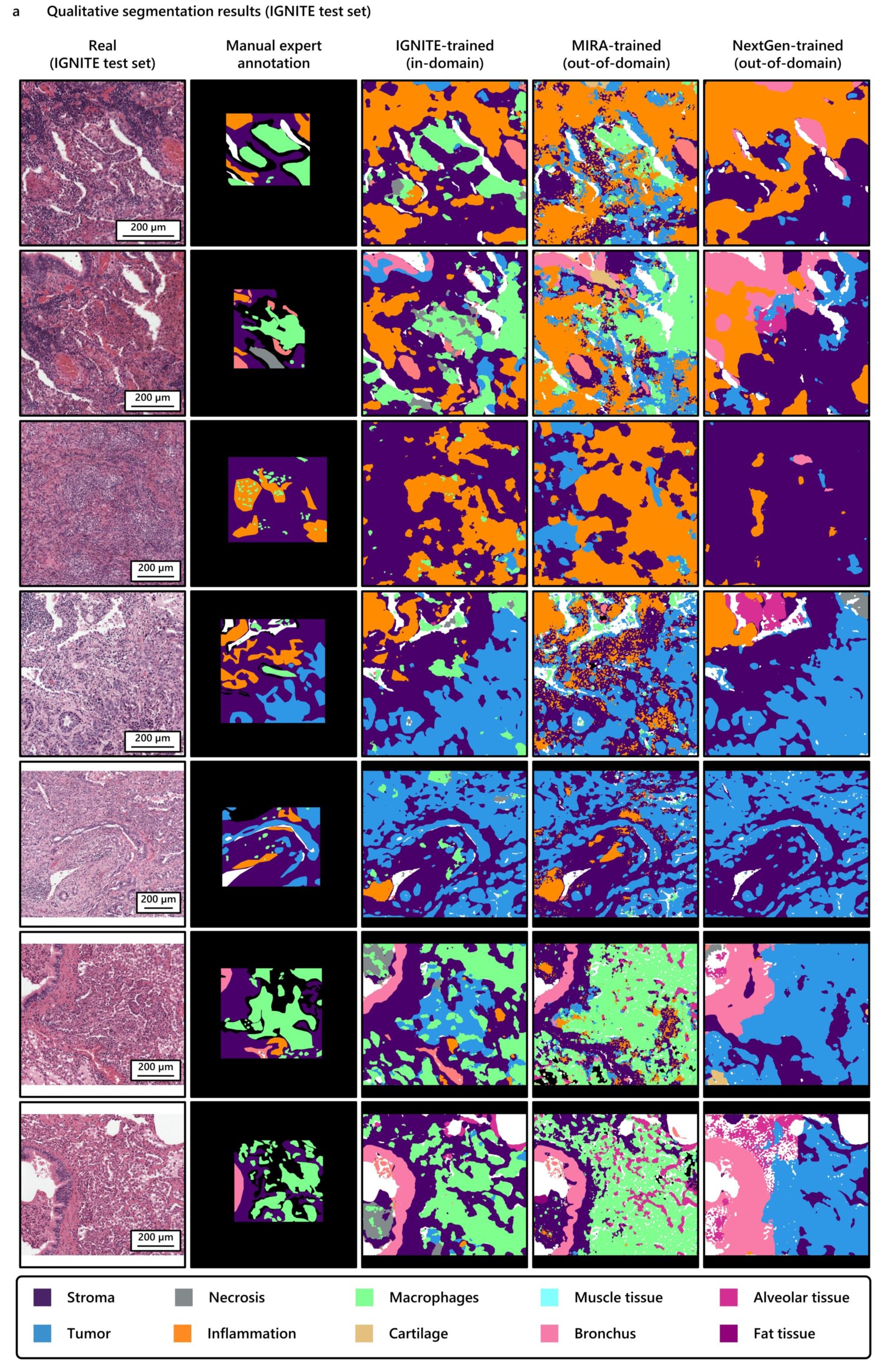}
    \caption{\textbf{Additional qualitative results on IGNITE lung test images with reference annotations and predictions from models trained on IGNITE, synthetic MIRA images or NextGen.}
 IGNITE test images, manual reference annotations and predictions
from IGNITE-trained, MIRA-trained and NextGen-trained models.
Black regions in the reference panels indicate areas without annotations. Scale bars, 200\,\(\mu\)m.}
    \label{supp:figure-11-qualitative-IGNITE-4}
\end{figure}

\begin{figure}[!ht]
    \centering
    \includegraphics[width=0.9\textwidth]{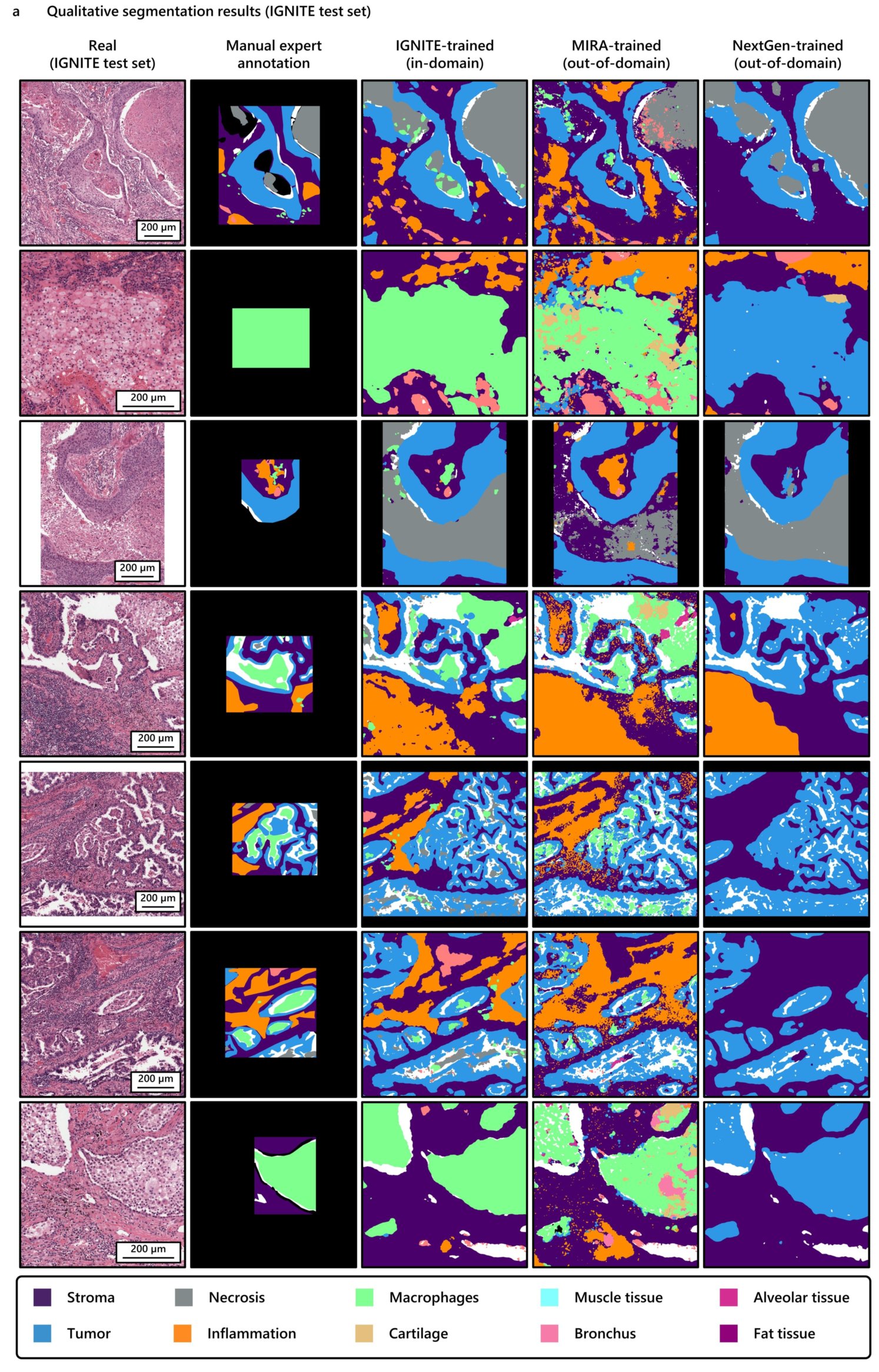}
    \caption{\textbf{Additional qualitative results on IGNITE lung test images with reference annotations and predictions from models trained on IGNITE, synthetic MIRA images or NextGen.}
 IGNITE test images, manual reference annotations and predictions
from IGNITE-trained, MIRA-trained and NextGen-trained models.
Black regions in the reference panels indicate areas without annotations. Scale bars, 200\,\(\mu\)m.}
    \label{supp:figure-12-qualitative-IGNITE-5}
\end{figure}

\begin{figure}[!ht]
    \centering
    \includegraphics[width=0.9\textwidth]{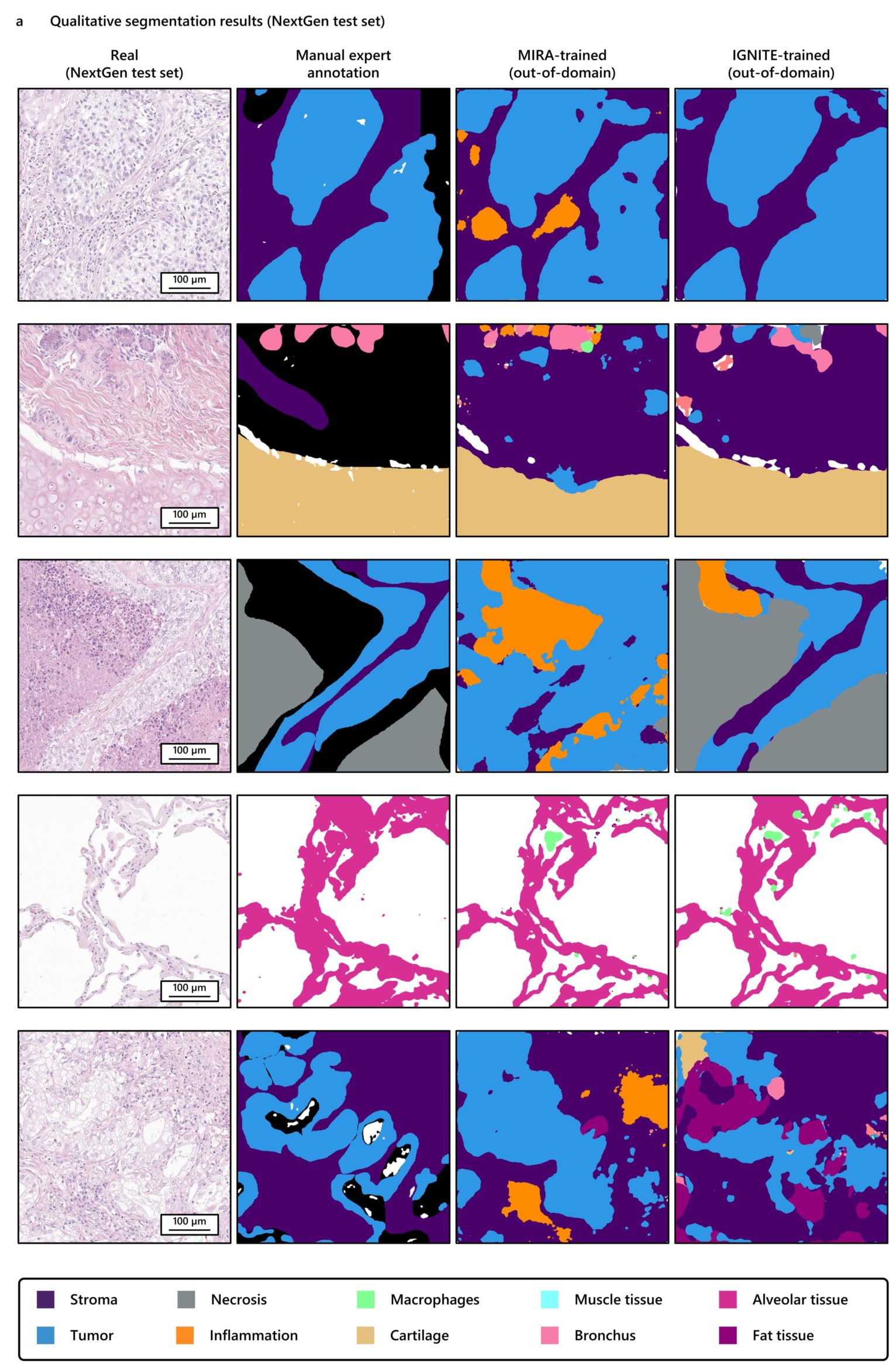}
    \caption{\textbf{Additional qualitative results on NextGen \acf{nsclc} images with reference annotations and predictions from models trained on IGNITE and synthetic MIRA images.} NextGen \ac{nsclc} images, manual expert reference annotations and predictions from MIRA-trained and IGNITE-trained models. Black regions in the reference panels indicate areas without annotations. Scale bars, 100\,\(\mu\)m.}
    \label{supp:figure-13-qualitative-NextGen-1}
\end{figure}

\begin{figure}[!ht]
    \centering
    \includegraphics[width=0.9\textwidth]{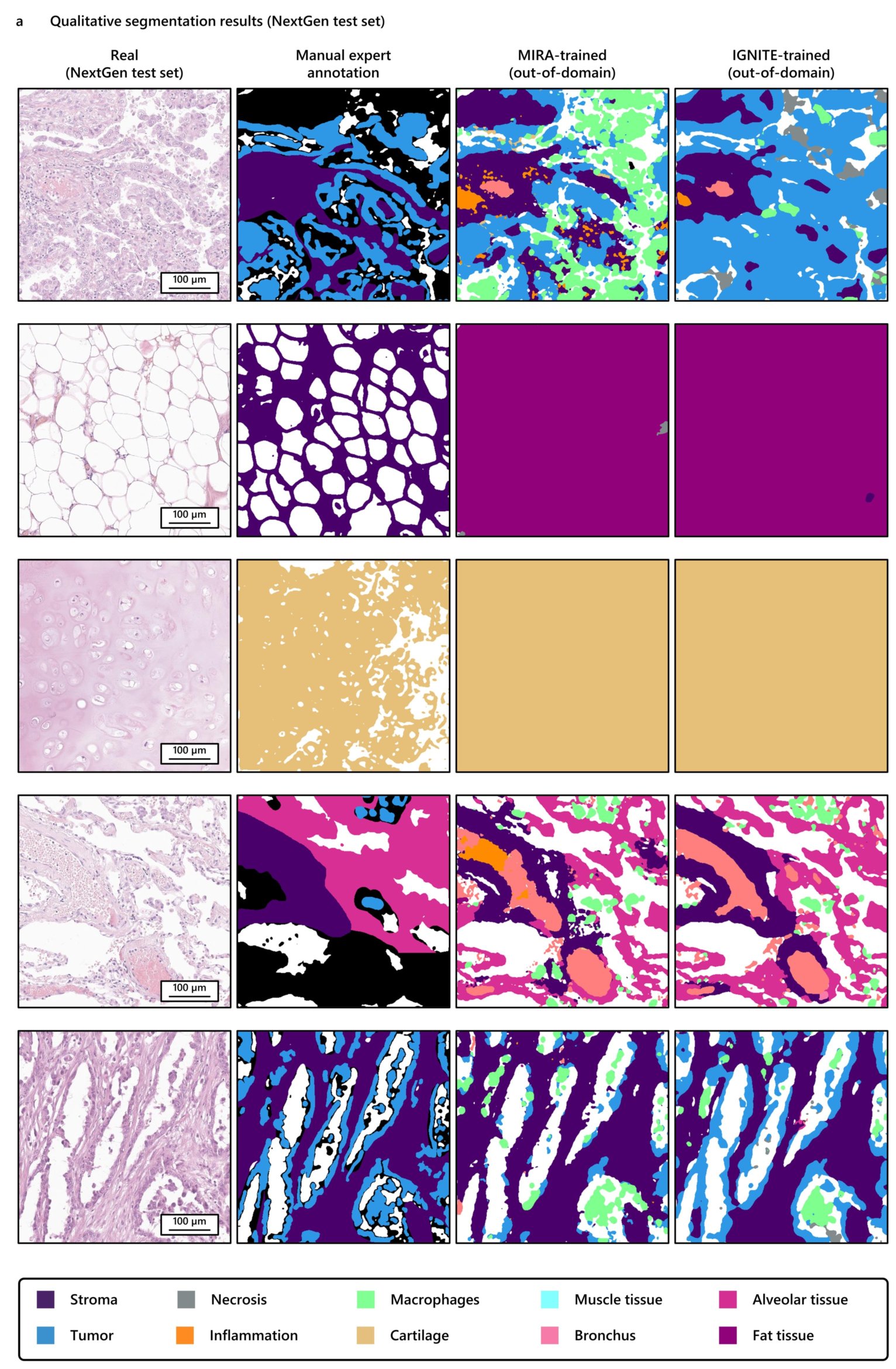}
    \caption{\textbf{Additional qualitative results on NextGen \acf{nsclc} images with reference annotations and predictions from models trained on IGNITE and synthetic MIRA images.}
 NextGen \ac{nsclc} images, manual expert reference annotations and predictions from MIRA-trained and IGNITE-trained models. Black regions in the reference panels indicate areas without annotations. Scale bars, 100\,\(\mu\)m.}
    \label{supp:figure-14-qualitative-NextGen-2}
\end{figure}

\begin{figure}[!ht]
    \centering
    \includegraphics[width=0.9\textwidth]{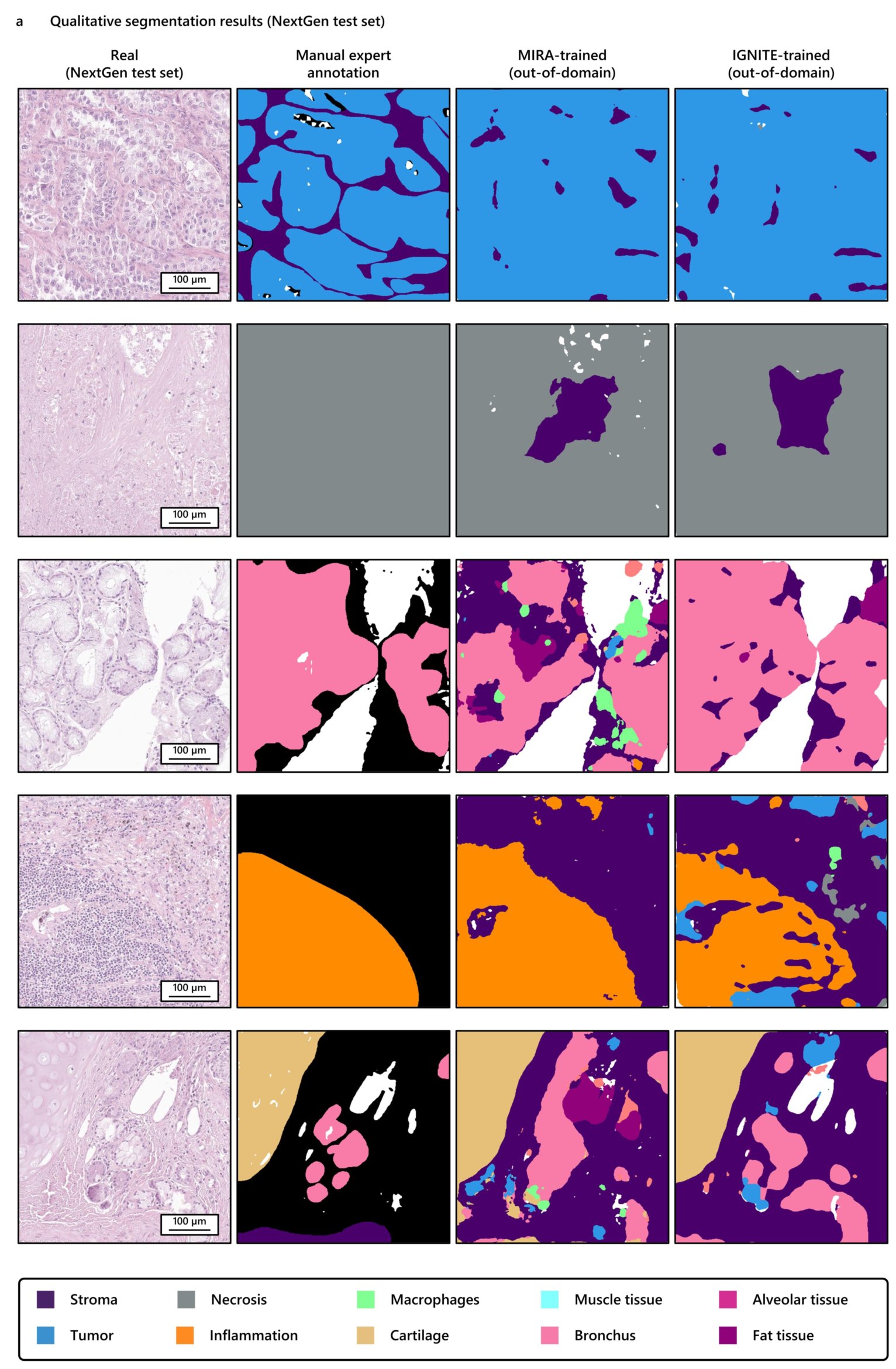}
    \caption{\textbf{Additional qualitative results on NextGen \acf{nsclc} images with reference annotations and predictions from models trained on IGNITE and synthetic MIRA images.}
 NextGen \ac{nsclc} images, manual expert reference annotations and predictions from MIRA-trained and IGNITE-trained models.
Black regions in the reference panels indicate areas without annotations. Scale bars, 100\,\(\mu\)m.}
    \label{supp:figure-15-qualitative-NextGen-3}
\end{figure}

\begin{figure}[!ht]
    \centering
    \includegraphics[width=0.95\textwidth]{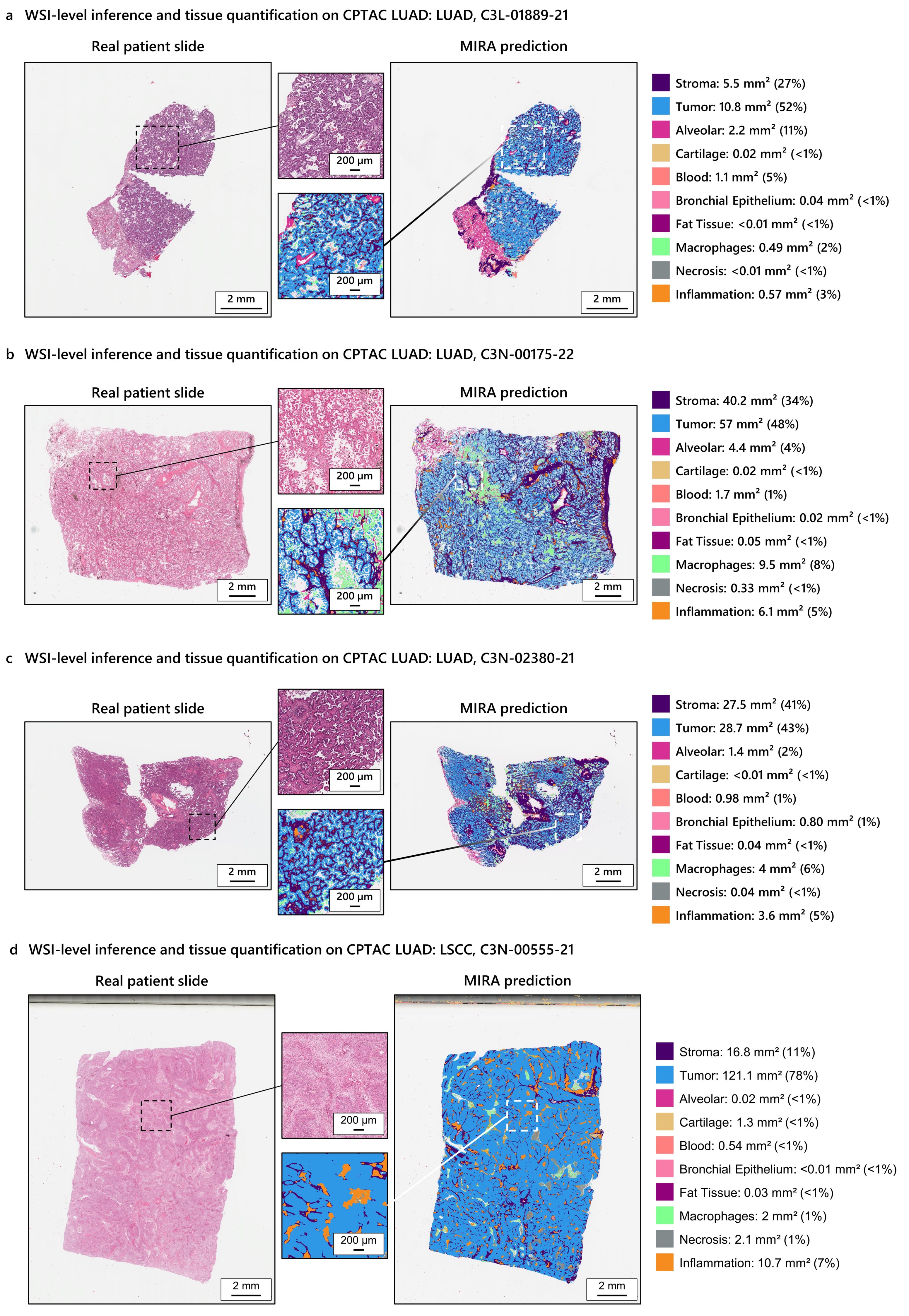}
    \caption{\textbf{Qualitative segmentation and whole-slide tissue
quantification on real-world CPTAC LUAD and LUSC images of the synthetic MIRA model.}
\textbf{a-c} MIRA inference and segmentation-based quantification of real-world patient samples of lung adenocarcinoma (LUAD).
\textbf{d} MIRA inference and segmentation-based quantification of real-world patient sample images of lung squamous cell carcinoma (LUSC). Scale bars, 2mm (whole-slide images) and 200\,\(\mu\)m (crops).}
    \label{supp:figure-16-qualitative-CPTAC}
\end{figure}

\begin{figure}[!ht]
    \centering
    \includegraphics[width=0.95\textwidth]{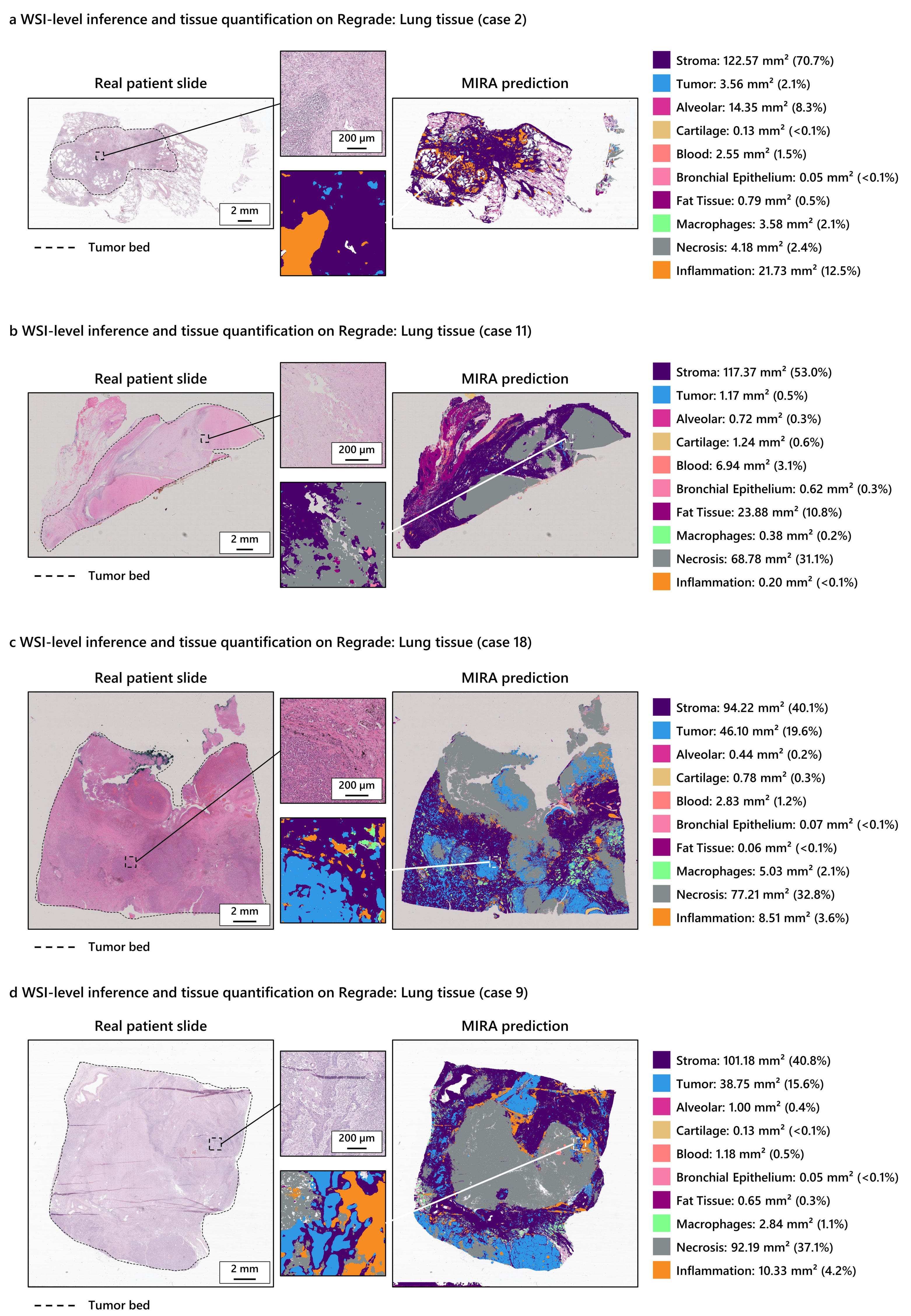}
    \caption{\textbf{Qualitative segmentation and whole-slide tissue
quantification on real-world \acf{nsclc} images from the Regrade study.}
\textbf{a-d} MIRA inference and segmentation-based quantification of real-world \ac{nsclc} patient samples of lung tissue after neoadjuvant chemoimmunotherapy. Scale bars, 2mm (whole-slide images) and 200\,\(\mu\)m (crops).}
    \label{supp:figure-17-regrade-lung}
\end{figure}

\begin{figure}[!ht]
    \centering
    \includegraphics[width=0.95\textwidth]{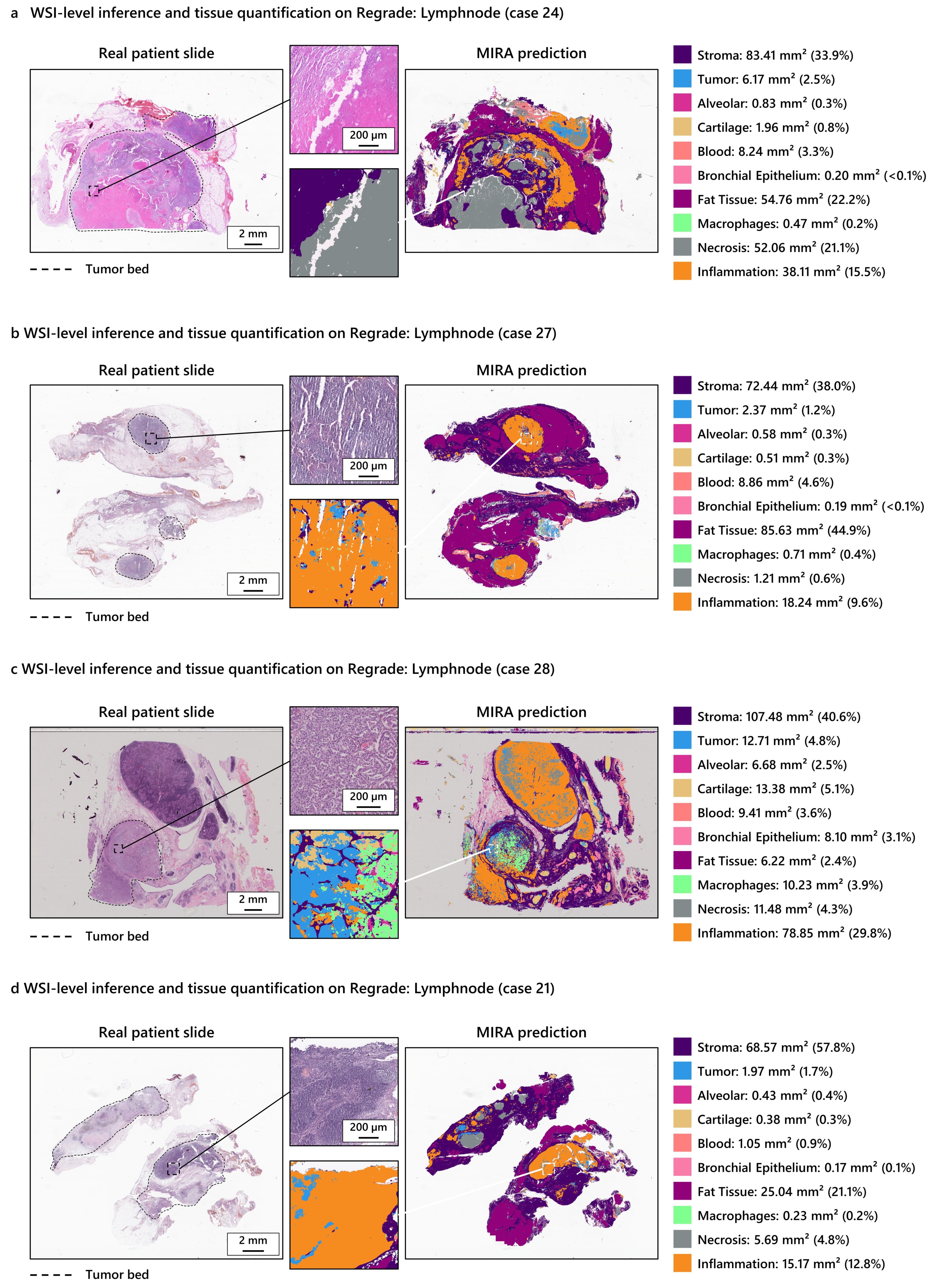}
    \caption{\textbf{Qualitative segmentation and whole-slide tissue
quantification on real-world \acf{nsclc} images from the Regrade study.}
\textbf{a-d} MIRA inference and segmentation-based quantification of real-world \ac{nsclc} patient samples of lymph node tissue after neoadjuvant chemoimmunotherapy. Scale bars, 2mm (whole-slide images) and 200\,\(\mu\)m (crops).}
    \label{supp:figure-18-regrade-lymphnode}
\end{figure}

\clearpage
\begin{figure}[!ht]
    \centering
    \includegraphics[width=0.7\textwidth]{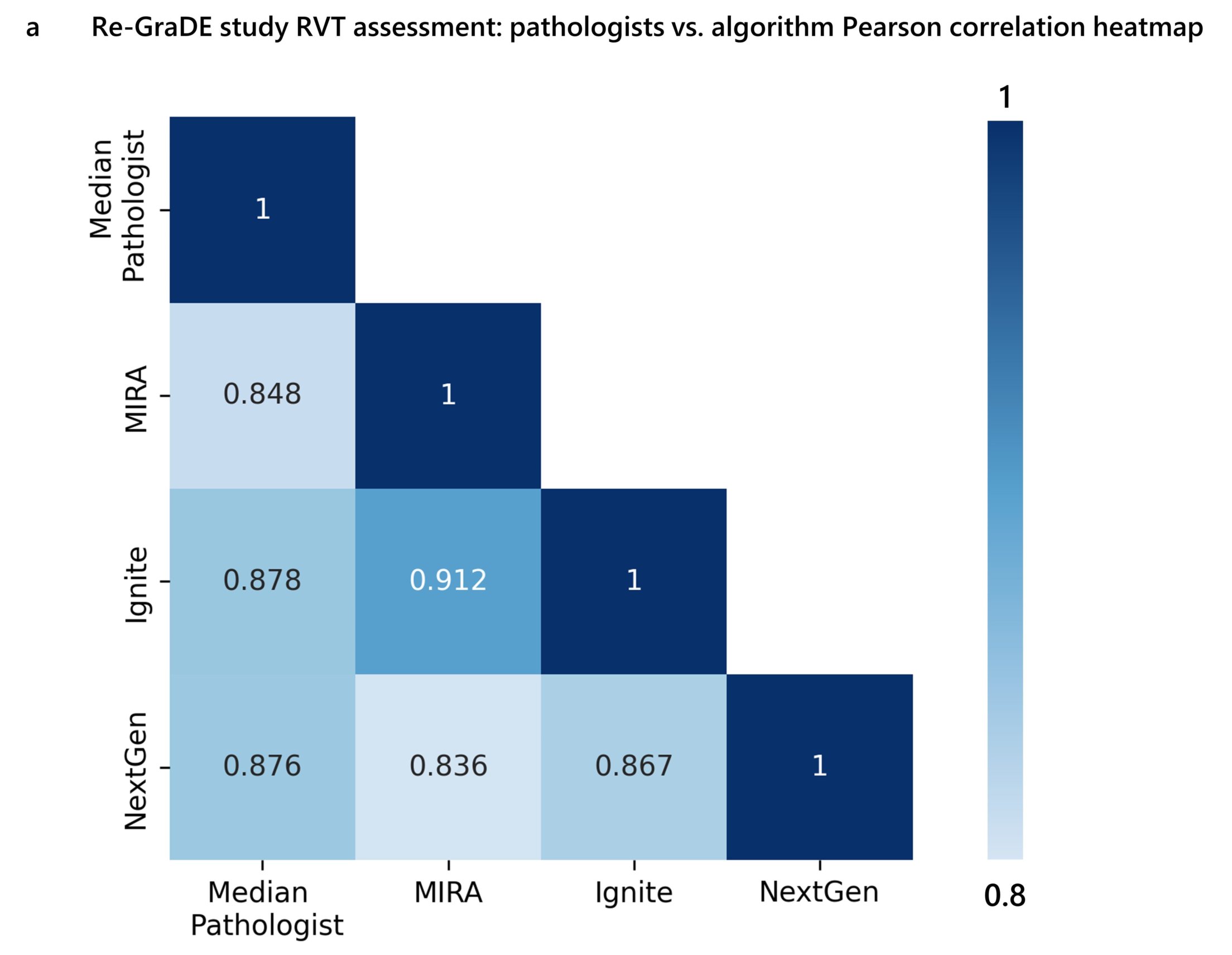}
    \caption{\textbf{Pairwise correlations of \ac{rvt} estimates in the Re-GraDE cohort.}
\textbf{a} Heatmap showing Pearson correlation coefficients between the median pathologist assessment and estimates from MIRA, IGNITE and NextGen across 30 specimens (20 lung resections and 10 lymph node specimens). Values indicate Pearson’s $r$; darker shading denotes stronger correlation.}
    \label{supp:figure-19-regrade-pearson}
\end{figure}

\end{document}